\documentclass[letterpaper]{article} % DO NOT CHANGE THIS
\usepackage[preprint]{aaai2027}
\usepackage[hyphens]{url}  % DO NOT CHANGE THIS
\usepackage{graphicx} % DO NOT CHANGE THIS
\usepackage{natbib}  % DO NOT CHANGE THIS AND DO NOT ADD ANY OPTIONS TO IT
\usepackage{caption} % DO NOT CHANGE THIS AND DO NOT ADD ANY OPTIONS TO IT
\usepackage{booktabs}
\usepackage{amsmath}
\usepackage{amssymb}
\usepackage{multirow}
\usepackage{array}
\usepackage{xcolor}
\usepackage{colortbl}
\usepackage{xspace}

\newcommand{\ours}{OPAL\xspace}

\title{OPAL: Opponent-Aware Planning with Beliefs over Hidden Preferences \\ for LLM Agents under Incomplete Information}
\author{
    Li Yunfan\textsuperscript{\rm 1,\rm 2},
    Yu Zhao\textsuperscript{\rm 1,\rm 2},
    Jiatang Luo\textsuperscript{\rm 1,\rm 2},
    Jiawei Wang\textsuperscript{\rm 3},
    Bingbing Xu\textsuperscript{\rm 1,\rm 2}\corresponding,
    Huawei Shen\textsuperscript{\rm 1,\rm 2}
}
\affiliations{
    \textsuperscript{\rm 1}University of Chinese Academy of Sciences\\
    \textsuperscript{\rm 2}State Key Laboratory of AI Safety, Institute of Computing Technology, Chinese Academy of Sciences\\
    \textsuperscript{\rm 3}National University of Singapore\\
    \{liyunfan24s, xubingbing\}@ict.ac.cn
}

\begin{document}

\maketitle
\begin{abstract}
Large language model (LLM) agents have progressed from generating responses to making multi-step decisions, yet most planning frameworks assume complete information: participants are truthful and all decision-relevant information is exposed. Real interaction is often incomplete-information, as in negotiation, auctions, and strategic dialogue, where other participants' payoff-relevant attributes form a hidden type and public behavior may deliberately mislead. Our analysis shows that conventional methods degrade sharply in such settings, with ReAct losing over 20\% of its performance. Directly querying the LLM for the opponent's hidden state proves inaccurate, overconfident, and unstable as evidence accumulates. Furthermore, an accurate belief is in itself insufficient, since supplying it as prompt text typically collapses it to the most likely type at decision time, leaving remaining uncertainty unused in action selection. We therefore propose Opponent-Aware Planning (OPAL) to provide both an informative belief and a plan that remains sound while the type is in doubt. Rather than eliciting absolute probabilities, OPAL asks the LLM only for relative comparisons between adjacent values and aggregates them under an explicit bounded update, yielding a stable belief as evidence accrues. OPAL then transfers this belief into a compact set of plausible types and evaluates each candidate action by its worst case across the set, turning residual uncertainty into a robust decision instead of committing to a single state. Across incomplete-information environments, OPAL achieves substantial gains over the strongest baselines under both standard and strategically misleading settings, with extensive controls and ablations confirming the contributions of its belief and planning design.
\end{abstract}

% Placeholder links: replace TODO URLs after uploading code to GitHub and extended version to arXiv.
\begin{links}
    \link{Code}{https://github.com/RicardoYLLL/OPAL}
\end{links}

\section{Introduction}

Large language model (LLM) agents are expanding the role of language models from generating responses to making autonomous decisions. By perceiving task context, reasoning over intermediate states, interacting with tools, and executing multi-step plans, they enable complex forms of task completion, interactive simulation, and strategic reasoning.

Planning frameworks such as ReAct~\cite{Yao2022ReActSR}, Tree-of-Thought~\cite{Yao2023TreeOT}, LATS~\cite{Zhou2023LanguageAT}, and Reflexion~\cite{Shinn2023ReflexionLA} typically formulate an agent as a decision maker that observes the environment, reasons over the state, and selects actions. While effective in single-agent and cooperative multi-agent tasks, these methods largely rely on observations that are complete or faithfully revealed through interaction, where other participants are absent or broadly aligned with the agent's objective.

\begin{figure*}[t]
    \centering
    \includegraphics[width=\textwidth]{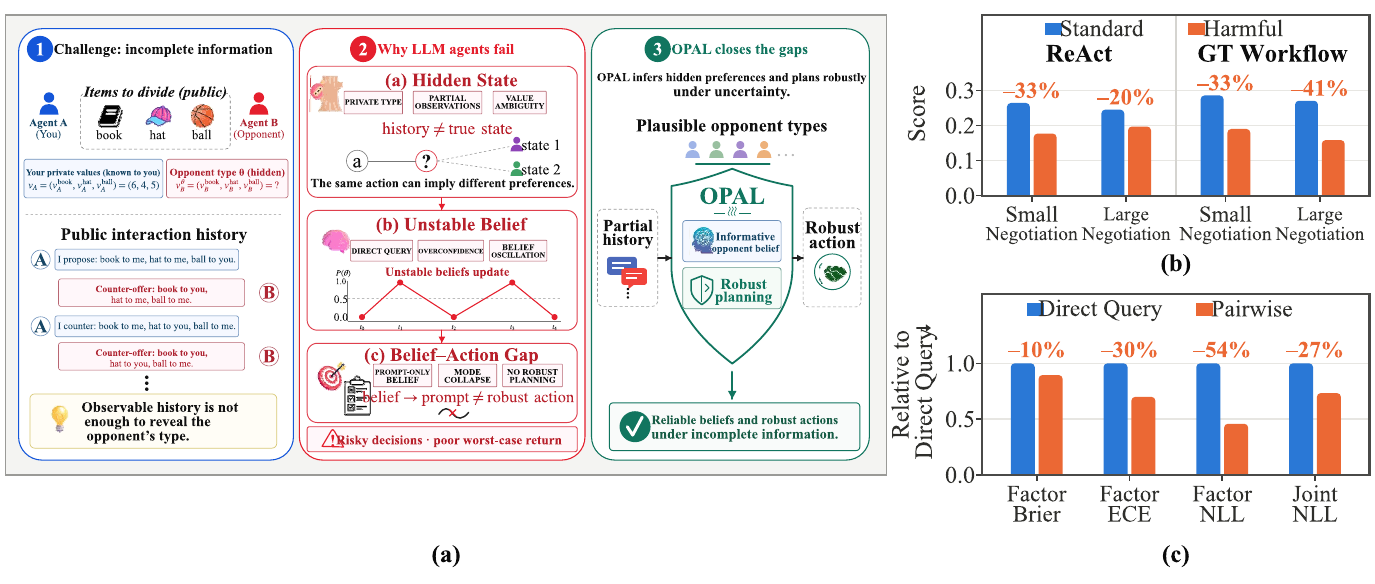}
    \caption{Motivation and overview of \ours. (a) The incomplete-information setting and the high-level role of \ours. (b) Performance degradation against strategically misleading opponents. (c) Limitations of direct opponent-state querying.}
    \label{fig:intro}
\end{figure*}

However, many real-world interactions are neither purely cooperative nor fully observable. Negotiation, auctions, social deduction, and strategic or social dialogue all involve hidden payoff-relevant opponent states, such as private valuations, preferences, identities, and goals~\cite{Lewis2017DealON,Bianchi2024HowWC,Zhou2023SOTOPIAIE,Light2023FromTT,Yao2025SPINBenchHW,Georgousis2026EvaluatingCS}. As illustrated in Figure~\ref{fig:intro}(a), an agent observes its own private values and the public history, but not the opponent's hidden state. Figure~\ref{fig:intro}(b) shows that representative LLM agents suffer substantial drops in normalized task return—their Standard-to-Harmful degradation—when moving from adaptive, non-deceptive \textbf{Standard} opponents to strategically misleading \textbf{Harmful} opponents that bluff or make hardball demands. Reliable action selection therefore requires both tracking hidden opponent information and planning effectively while that estimate remains uncertain.

A natural approach is to query LLMs directly to estimate the hidden opponent state or predict responses~\cite{Hua2024GametheoreticLA,Liu2026ScalingIC,Fu2023ImprovingLM,Akata2023PlayingRG,Gandhi2023StrategicRW,Abdelnabi2023CooperationCA,Guo2023SuspicionAgentPI,Gmytrasiewicz2005AFF}. Yet, as shown in Figure~\ref{fig:intro}(c), shared-trajectory evaluation reveals Direct Query produces inaccurate, overconfident, and unstable beliefs, echoing broader findings on LLM probability elicitation and belief updating~\citep{Sobotka2026WhyDL,Tian2023JustAF,Kadavath2022LanguageM,Cao2026SOMSO,Kwon2024AreLE,Imran2025AreLB}. Moreover, even a well-behaved belief is insufficient if supplied merely as prompt text or collapsed to a single most likely state at decision time, leaving residual uncertainty unused during action selection.

We argue that effective planning under incomplete information requires two properties: (1) \textbf{Informativeness}, extracting decision-useful behavioral cues into a stable, posterior-like opponent belief without overconfident drift; and (2) \textbf{Robustness}, preserving strong decision value across plausible states while the true opponent state remains uncertain. We therefore propose \textbf{Opponent-Aware Planning (\ours)}, a training-free inference-time framework for LLM agents. For informativeness, \ours factorizes the hidden opponent state, elicits signed ordinal comparisons between adjacent factor values, and aggregates them via KL-bounded belief updates. For robustness, it forms a compact, compute-bounded set of belief-supported opponent states, predicts state-conditioned responses and branch values, and selects actions via maximin evaluation across that set. Together, these modules form a closed loop from newly observed behavior to uncertainty-aware action selection.

We evaluate \ours across two hidden-value negotiation environments with GPT-5-mini and DeepSeek-V4-Flash, supplemented by a preliminary transfer study on non-ordinal social goals in SOTOPIA~\cite{Zhou2023SOTOPIAIE}. Across the evaluated settings, \ours achieves the highest aggregate and Harmful-opponent returns, while mechanism controls clarify how bounded belief updates and worst-case multi-state evaluation each contribute.

Our contributions are as follows:
\begin{itemize}
    \item \textbf{Problem Diagnosis}: We study incomplete-information interactions with hidden opponent states and show that existing LLM planners degrade sharply under strategic misdirection, while direct LLM belief querying suffers from severe overconfidence and update instability.

    \item \textbf{Inference-Time Framework}: We propose \ours, coupling KL-bounded pairwise opponent-belief updates—which temper noisy judgments while retaining useful history signals—with state-conditioned maximin planning over a compact set of plausible opponent states.

    \item \textbf{Controlled Empirical Validation}: Across two tasks, two LLM backbones, and a preliminary SOTOPIA transfer test, we validate \ours through same-belief, compute-matched, frozen-prior, bounded-update, and matched maximin-versus-expectation controls, alongside retained-set coverage and sensitivity analyses.
\end{itemize}

\section{Related Work}

\paragraph{Reasoning and planning with LLM agents.}
Chain-of-thought elicits intermediate reasoning~\cite{Wei2022ChainOT}; ReAct interleaves reasoning with actions~\cite{Yao2022ReActSR}; Tree-of-Thought searches alternative paths~\cite{Yao2023TreeOT}; Reflexion uses verbal feedback~\cite{Shinn2023ReflexionLA}; and LATS combines tree search with LLM value estimation~\cite{Zhou2023LanguageAT}. These methods improve multi-step execution, but generally do not maintain an explicit distribution over another agent's payoff-relevant private state.

\begin{figure*}[t]
    \centering
    \includegraphics[width=\textwidth]{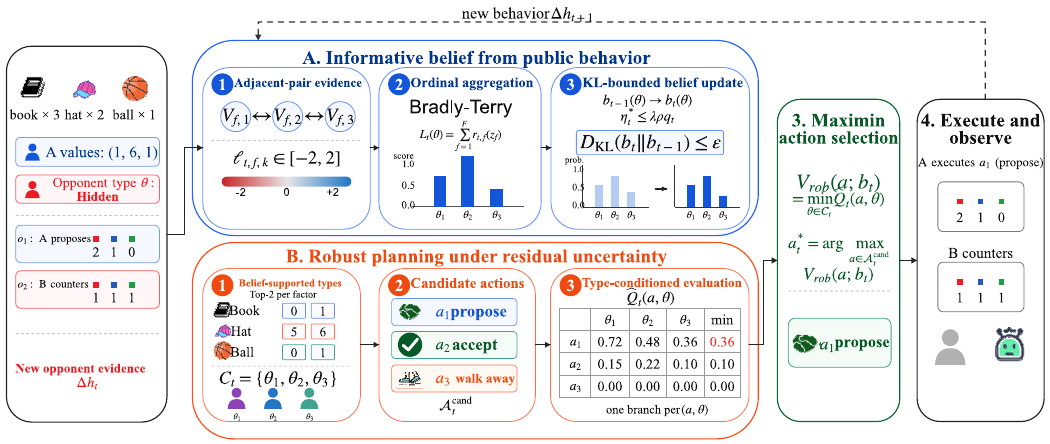} % TODO: rename to ASCII filename (e.g., Figures/method_overview.png) before final AAAI zip upload
    \caption{Overview of \ours. \ours turns public behavior into an informative opponent belief, plans across a compact set of belief-supported opponent states, and selects actions through opponent-state-conditioned maximin evaluation. Newly observed behavior informs the next decision.}
    \label{fig:method_overview}
\end{figure*}

\paragraph{Strategic LLM agents and opponent modeling.}
Prior work studies Diplomacy in CICERO~\cite{doi:10.1126}, negotiation behavior~\cite{Fu2023ImprovingLM,Abdelnabi2023CooperationCA}, social interaction~\cite{Zhou2023SOTOPIAIE}, Werewolf-style games~\cite{Xu2023ExploringLL,Bailis2024WerewolfAA}, and higher-order strategic reasoning~\cite{Gandhi2023StrategicRW,Zhang2024KLevelRE,Akata2023PlayingRG,Li2023TheoryOM}. For explicit opponent modeling, Hypothetical Minds revises natural-language hypotheses~\cite{Cross2024HypotheticalMS}, EMO refines multi-opponent models~\cite{Yu2025LLMBasedEM}, and SOM uses structural causal representations~\cite{Cao2026SOMSO}, but these approaches typically emphasize a best hypothesis, a textual model, or next-action prediction.

\paragraph{Belief and robust planning under incomplete information.}
Bayesian games formalize hidden states and beliefs~\cite{Harsanyi1967GamesWI}, I-POMDPs embed other-agent models in belief planning~\cite{Gmytrasiewicz2005AFF,Albrecht2018AutonomousAM}, Bayesian-CFR couples posterior learning with regret minimization~\cite{Zhang2024ModelingOP}, and quantized opponent models learn a compact type catalogue for belief planning~\cite{NEURIPS2025_24f10950}. Robust MDPs optimize against adverse models in an uncertainty set~\cite{Iyengar2005RobustDP,Nilim2005RobustCO}, while Bradley--Terry maps pairwise judgments to ordinal scores~\cite{Bradley1952RankAO}. Unlike methods assuming evaluable likelihoods or learned model catalogues, \ours provides a training-free LLM interface that constructs bounded ordinal beliefs and turns residual uncertainty into opponent-state-conditioned maximin planning.

\section{Method: Opponent-Aware Planning}
\label{sec:method}

We propose \textbf{Opponent-Aware Planning (\ours)} for LLM agents under incomplete information. As shown in Figure~\ref{fig:method_overview}, \ours connects the two requirements introduced above: constructing an informative belief from partial public behavior and making robust decisions while the opponent state remains uncertain. Given the public history, the focal agent's private state, its legal actions, and any prior opponent belief, \ours constructs and incrementally refines a belief over opponent states, then evaluates candidate actions across multiple belief-supported opponent states.

\subsection{Problem Formulation}
\label{sec:problem_formulation}

We consider a focal agent $i$ interacting with an opponent whose payoff-relevant state is hidden. At decision point $t$, the method receives
\begin{equation}
    \mathcal I_t=(h_t,\theta_i,\mathcal A_t,b_{t-1}),
\end{equation}
where $h_t$ is the public sequence of structured actions and utterances, $\theta_i$ is the focal private state, $\mathcal A_t$ is the legal-action set, and $b_{t-1}\in\Delta(\Theta)$ is the opponent belief. The opponent state $\theta=(z_1,\ldots,z_F)$ has ordered factors $z_f\in\mathcal Z_f=\{v_{f,1},\ldots,v_{f,K_f}\}$ (when hidden states lack ordered factors, $\Theta$ instead consists of discrete natural-language hypotheses). Because the likelihood is unknown and public language may be strategic, $b_t$ is a posterior-like belief state rather than a calibrated Bayesian posterior.

Figure~\ref{fig:method_overview} follows the computation
\begin{equation}
    \Delta h_t \longrightarrow b_t \longrightarrow \mathcal C_t
    \longrightarrow \widehat Q_t(a,\theta) \longrightarrow a_t^* .
\end{equation}
New opponent behavior $\Delta h_t$ updates the belief; the belief defines a compact set $\mathcal C_t$ of plausible joint opponent states; and opponent-state-conditioned evaluation produces the legal output action $a_t^*$.

\subsection{Belief Construction from Public Behavior}
\label{sec:informative_belief}

This subsection explains how \ours converts newly observed public behavior into an informative and stable joint belief. It first extracts local ordinal evidence through adjacent-value comparisons, then aggregates that evidence and applies a reliability-scaled, KL-bounded update to the previous belief.

\subsubsection{Incremental Adjacent-Pair Evidence}
\label{sec:incremental_pairwise}

For each ordered factor, \ours compares adjacent values rather than asking the LLM to regenerate absolute probabilities. Let $e_{f,k}=(v_{f,k},v_{f,k+1})$ denote an adjacent edge. From only the newly observed opponent events $\Delta h_t$, one batched call over all $\sum_{f=1}^{F}(K_f-1)$ adjacent pairs returns
\begin{equation}
\begin{aligned}
    \ell_{t,f,k}
    &=
    \operatorname{LLMScore}
    (\Delta h_t,h_{<t};e_{f,k}),\\
    \ell_{t,f,k}
    &\in[-2,2].
\end{aligned}
\end{equation}
Here $\ell_{t,f,k}$ is an LLM-estimated signed log-likelihood-ratio score clipped to $[-2,2]$, rather than a calibrated likelihood ratio. Its sign indicates which value better explains the observation and its magnitude indicates evidence strength. The prompt includes the structured action, public utterance, and legal alternatives at that decision point; earlier history supplies context but is not counted again as new evidence.

\subsubsection{Evidence Aggregation and Bounded Belief Update}
\label{sec:bounded_update}

As illustrated by the belief-update path in Figure~\ref{fig:method_overview}, the adjacent judgments are converted into coherent factor scores with a regularized Bradley--Terry model~\cite{Bradley1952RankAO}. Let $y_{t,f,k}=\sigma(\ell_{t,f,k}/\tau)$. We compute
\begin{equation}
\begin{aligned}
    \mathbf r_{t,f}
    &=
    \arg\min_{\mathbf r:\sum_k r_k=0}
    \mathcal L_{t,f}(\mathbf r),\\
    \mathcal L_{t,f}(\mathbf r)
    &=
    \sum_{k=1}^{K_f-1}
    \operatorname{CE}
    \!\left(y_{t,f,k},\sigma(r_k-r_{k+1})\right)
    +\frac{\mu}{2}\|\mathbf r\|_2^2,\\
    L_t(\theta)
    &=\sum_{f=1}^{F}r_{t,f}(z_f),
\end{aligned}
\end{equation}
where $\operatorname{CE}$ is binary cross-entropy and $L_t(\theta)$ is the joint evidence score.

Evidence coverage $q_t\in[0,1]$ (the fraction of requested adjacent pairs validly returned), fixed reliability $\rho=0.5$, and base strength $\lambda=1.0$ give the requested strength $\eta_t=\lambda\rho q_t$. \ours exponentially reweights the previous belief but chooses the largest strength that satisfies a KL trust region ($\epsilon=0.02$):
\begin{equation}
\begin{aligned}
    \bar b_t^{(\eta)}(\theta)
    &=
    \frac{b_{t-1}(\theta)e^{\eta L_t(\theta)}}
    {\sum_{\theta'} b_{t-1}(\theta')e^{\eta L_t(\theta')}},
    \\[4pt]
    \eta_t^*
    &= \max_{0 \le \eta \le \eta_t}\ \eta
    \\
    &\quad \text{s.t.}\quad
    D_{\mathrm{KL}}\!\left(
        \bar b_t^{(\eta)} \Vert b_{t-1}
    \right) \le \epsilon,
    \\[4pt]
    b_t
    &= \bar b_t^{(\eta_t^*)}.
\end{aligned}
\end{equation}
This generalized-Bayes update lets new behavior refine the belief while preventing one erroneous LLM judgment from causing an arbitrarily large shift.

\subsection{Robust Belief-Conditioned Planning}
\label{sec:robust_planning}

This subsection explains how \ours turns residual belief uncertainty into explicit constraints on action evaluation. It first constructs a compact set of belief-supported opponent states, then generates and evaluates candidate actions separately under each retained opponent state before the final robust selection.

\subsubsection{Belief-Supported Opponent-State Construction}
\label{sec:credible_types}

The planning path in Figure~\ref{fig:method_overview} retains several belief-supported explanations while bounding inference cost. Let $b_{t,f}$ be the marginal of factor $f$ and $\mathcal D_{t,f}=\operatorname{Top2}(b_{t,f})$. We form
\begin{equation}
\begin{aligned}
    \Theta_t^{\mathrm{fac}}
    &=
    \{\theta\in\Theta:\theta_f\in\mathcal D_{t,f},\ \forall f\},\\
    \widehat\theta_t
    &=
    \arg\max_{\theta\in\Theta_t^{\mathrm{fac}}}b_t(\theta),\\
    \mathcal C_t
    &=
    \operatorname{Top}_{C}
    \{\theta\in\Theta_t^{\mathrm{fac}}:
    b_t(\theta)\geq\alpha b_t(\widehat\theta_t)\}.
\end{aligned}
\end{equation}
Here $\widehat\theta_t$ denotes the mode within the factor-truncated set $\Theta_t^{\mathrm{fac}}$ (whereas single-state MAP and modal controls use the global mode on $\Theta$). Thus, $\mathcal C_t$ is a compute-bounded planning set rather than a statistical credible interval; we use $\alpha=0.30$ and $C=3$.

\subsubsection{Candidate Generation and Opponent-State-Conditioned Evaluation}
\label{sec:type_conditioned_value}

Conditioned on $\mathcal I_t$, $b_t$, and $\mathcal C_t$, an LLM proposes up to three distinct legal actions; invalid outputs use a deterministic fallback, and a legal accept action is additionally retained. For every candidate $a\in\mathcal A_t^{\mathrm{cand}}$ and opponent state $\theta\in\mathcal C_t$ ($O(MC)$ branches for $M=|\mathcal A_t^{\mathrm{cand}}|$ and $C=|\mathcal C_t|$), \ours predicts a response $\widehat o_{t+1}^{\,\theta}(a)$ and forms the resulting branch context $x_{t+1}^{a,\theta}$:
\begin{equation}
\begin{aligned}
    \widehat o_{t+1}^{\,\theta}(a)
    &=g_{\mathrm{resp}}(h_t,a,\theta),\\
    \widehat Q_t(a,\theta)
    &=
    \begin{cases}
        R(\tau), & \text{if the branch is terminal},\\
        g_{\mathrm{value}}(x_{t+1}^{a,\theta}),
        & \text{otherwise}.
    \end{cases}
\end{aligned}
\end{equation}
Terminal rewards come from the environment; nonterminal branches use the value model. Here $g_{\mathrm{resp}}$ and $g_{\mathrm{value}}$ are separate calls to the same base LLM: $g_{\mathrm{resp}}$ receives $h_t$, $a$, legal responses, and pinned $\theta$ (excluding $\theta_i$), whereas $g_{\mathrm{value}}$ receives $x_{t+1}^{a,\theta}$, $\theta_i$, and pinned $\theta$. Conditioning each branch on one opponent state prevents an unconstrained call from averaging over incompatible opponent explanations.

\begin{table*}[t]
\centering
{
\small
\begin{tabular}{lcccccccc}
\toprule
\multirow{2}{*}{\textbf{Method}}
& \multicolumn{2}{c}{\textbf{Small Negotiation}}
& \multicolumn{2}{c}{\textbf{Large Negotiation}}
& \multicolumn{4}{c}{\textbf{Aggregate}} \\
\cmidrule(lr){2-3}\cmidrule(lr){4-5}\cmidrule(lr){6-9}
& \textbf{Std.} & \textbf{Harm.}
& \textbf{Std.} & \textbf{Harm.}
& \textbf{Return$\uparrow$}
& \textbf{CVaR$_{0.1}\uparrow$}
& \textbf{Agree.$\uparrow$}
& \textbf{Degrad.$\downarrow$} \\
\midrule
\rowcolor[HTML]{EDEDED}
\multicolumn{9}{c}{\textbf{GPT-5-mini}} \\
\addlinespace[2pt]
ReAct+Direct & 0.2799 & 0.1649 & \textbf{0.2795} & \underline{0.2264} & \underline{0.2377} & 0.0560 & 0.852 & 0.0841 \\
ReAct+Pairwise & \textbf{0.3071} & 0.1489 & 0.2561 & 0.2162 & 0.2321 & 0.0687 & 0.852 & 0.0991 \\
ReAct & 0.2641 & 0.1769 & 0.2451 & 0.1970 & 0.2208 & 0.0541 & 0.852 & \underline{0.0677} \\
GT Workflow & 0.2856 & \underline{0.1900} & 0.2704 & 0.1583 & 0.2261 & \underline{0.0820} & 0.820 & 0.1038 \\
Hypothetical Minds & 0.2674 & 0.1409 & 0.2539 & 0.2117 & 0.2185 & 0.0388 & 0.836 & 0.0844 \\
\rowcolor[HTML]{E2F0D9}
\ours & \underline{0.2998} & \textbf{0.2728} & \underline{0.2742} & \textbf{0.2347} & \textbf{0.2704} & \textbf{0.1071} & \textbf{0.969} & \textbf{0.0332} \\
\midrule
\rowcolor[HTML]{EDEDED}
\multicolumn{9}{c}{\textbf{DeepSeek-V4-Flash}} \\
\addlinespace[2pt]
ReAct+Direct & 0.2662 & 0.1817 & 0.2675 & \underline{0.2425} & 0.2395 & 0.0769 & 0.891 & 0.0548 \\
ReAct+Pairwise & 0.2568 & 0.2193 & \underline{0.2687} & 0.2211 & \underline{0.2415} & \underline{0.1019} & \underline{0.938} & \underline{0.0426} \\
ReAct & 0.2674 & 0.1994 & 0.2467 & 0.1883 & 0.2255 & 0.0704 & 0.828 & 0.0631 \\
GT Workflow & 0.2642 & 0.2365 & 0.2619 & 0.1970 & 0.2399 & 0.0767 & 0.891 & 0.0463 \\
Hypothetical Minds & \underline{0.2730} & \underline{0.2483} & 0.2564 & 0.1822 & 0.2400 & 0.0789 & 0.883 & 0.0495 \\
\rowcolor[HTML]{E2F0D9}
\ours & \textbf{0.2787} & \textbf{0.2679} & \textbf{0.2785} & \textbf{0.2760} & \textbf{0.2753} & \textbf{0.1565} & \textbf{1.000} & \textbf{0.0066} \\
\bottomrule
\end{tabular}
}
\normalfont\normalsize
\caption{End-to-end results using GPT-5-mini and DeepSeek-V4-Flash against Standard and Harmful opponents (32 episodes per task--opponent cell). Bold and underlined values denote the best and second-best results within each model, respectively.}
\label{tab:main_results_models}
\end{table*}

\subsection{Action Selection and Online Loop}
\label{sec:action_selection}

The output is the legal candidate with the best worst-case value over the retained opponent states:
\begin{equation}
\begin{aligned}
    V_{\mathrm{rob}}(a;b_t)
    &=
    \min_{\theta\in\mathcal C_t}\widehat Q_t(a,\theta),\\
    a_t^*
    &=
    \arg\max_{a\in\mathcal A_t^{\mathrm{cand}}}
    V_{\mathrm{rob}}(a;b_t).
\end{aligned}
\end{equation}
This maximin output makes residual uncertainty operational: a plausible harmful opponent state can constrain an action whose downside would be hidden by mode-only or belief-averaged planning. Because $\mathcal C_t$ is truncated and $g_{\mathrm{resp}},g_{\mathrm{value}}$ are unvalidated LLM forecasts, $V_{\mathrm{rob}}$ reflects model-predicted worst-case value over $\mathcal C_t$ rather than a formal environmental worst-case guarantee. After $a_t^*$ is executed, observed opponent behavior becomes $\Delta h_{t+1}$, closing the belief-update and robust-planning loop in Figure~\ref{fig:method_overview}.

\section{Experiments}
\label{sec:experiments}

\begin{table*}[t]
\centering
{
\small
\setlength{\tabcolsep}{4.5pt}
\begin{tabular}{@{}lcccccc@{}}
\toprule
\multirow{2}{*}{\textbf{Contrast}}
& \multicolumn{3}{c}{\textbf{Overall Return}}
& \multicolumn{3}{c}{\textbf{Harmful Return}} \\
\cmidrule(lr){2-4}\cmidrule(lr){5-7}
& \textbf{$\Delta$} & \textbf{95\% CI} & \textbf{Holm $p$}
& \textbf{$\Delta$} & \textbf{95\% CI} & \textbf{Holm $p$} \\
\midrule
\multicolumn{7}{@{}l}{\textit{\ours\ minus mechanism baseline}} \\
\quad ReAct+Direct & +0.0327 & [0.0098, 0.0575] & .0204 & +0.0581 & [0.0170, 0.1024] & .0208 \\
\quad ReAct+Pairwise & +0.0383 & [0.0179, 0.0589] & .0064 & +0.0712 & [0.0390, 0.1056] & .0030 \\
\quad ReAct & +0.0496 & [0.0262, 0.0738] & .0027 & +0.0668 & [0.0290, 0.1086] & .0104 \\
\addlinespace[2pt]
\multicolumn{7}{@{}l}{\textit{Belief-augmented ReAct minus ReAct}} \\
\quad ReAct+Direct & +0.0169 & [$-0.0078$, 0.0427] & .4462 & +0.0087 & [$-0.0393$, 0.0594] & 1.0000 \\
\quad ReAct+Pairwise & +0.0113 & [$-0.0132$, 0.0348] & .4462 & $-0.0044$ & [$-0.0452$, 0.0345] & 1.0000 \\
\bottomrule
\end{tabular}
}
\normalfont\normalsize
\caption{Seed-blocked return comparisons over 16 seeds. Positive differences favor the first method named by each panel. Holm correction is applied separately to each panel and outcome (three OPAL contrasts or two belief-prompting contrasts).}
\label{tab:main_comparisons}
\end{table*}

Following the two challenges identified in the introduction, we evaluate whether LLM agents can construct stable opponent beliefs and leverage residual uncertainty for robust decisions across negotiation tasks, cross-domain transfer, ablations, budget and sensitivity analyses, and a case study.

\subsection{Experimental Setup}
\label{sec:exp_setup}

We evaluate \ours in multi-round incomplete-information negotiation under controlled opponent behaviors and matched seed protocols. Below we introduce the tasks, baselines and LLM backbones, and evaluation metrics.

\paragraph{Tasks.}
We construct a multi-round hidden-value negotiation task where a focal agent and an opponent hold private, potentially different item valuations and iteratively propose or accept allocations. \textsc{Negotiation-Small} has three item types ($27$ hidden opponent states) and \textsc{Negotiation-Large} has four ($625$ states). Each method faces both an adaptive, non-deceptive \textbf{Standard} opponent and a strategically misleading \textbf{Harmful} opponent.

\paragraph{Baselines and models.}
We compare \ours with five baselines: plain ReAct (no explicit belief); ReAct+Direct (LLM-queried opponent belief per step); ReAct+Pairwise (same-belief control using \ours's Pairwise belief); GT Workflow~\cite{Hua2024GametheoreticLA} (multi-stage game-theoretic revision); and Hypothetical Minds~\cite{Cross2024HypotheticalMS} (scored natural-language hypotheses). All methods run on GPT-5-mini and DeepSeek-V4-Flash over $16$ seeds and reciprocal roles ($128$ episodes per method and model).

\paragraph{Metrics.}
We report Normalized Return, Harmful Return, Standard-to-Harmful Degradation, lower-tail $\operatorname{CVaR}_{0.1}$, and Agreement.

\subsection{Main Results}
\label{sec:main_results}

\begin{table}[t]
\centering
{
\small
\setlength{\tabcolsep}{2pt}
\begin{tabular}{@{}lccccc@{}}
\toprule
\textbf{Metric} & \textbf{DQ} & \textbf{PW} & $\boldsymbol{\Delta}$ & \textbf{95\% CI} & $\boldsymbol{p_{\mathrm{H}}}$ \\
\midrule
Brier$\downarrow$ & 0.8555 & \textbf{0.7658} & +0.0898 & [0.0307, 0.1495] & .0243 \\
Factor NLL$\downarrow$ & 3.0979 & \textbf{1.4194} & +1.6785 & [0.8250, 2.6425] & .0060 \\
ECE$\downarrow$ & 0.1832 & \textbf{0.1281} & \multicolumn{3}{c}{descriptive} \\
Joint NLL$\downarrow$ & 6.9640 & \textbf{5.1067} & +1.8573 & [0.9392, 2.8610] & .0060 \\
NLL AUC$\downarrow$ & 2.1716 & \textbf{1.3856} & +0.7860 & [0.4778, 1.1220] & .0002 \\
PUR$\uparrow$ & 0.2887 & \textbf{0.3710} & +0.0823 & [0.0142, 0.1437] & .0323 \\
WDD$\downarrow$ & 1.8614 & \textbf{0.0497} & +1.8118 & [1.0767, 2.6101] & .0002 \\
\bottomrule
\end{tabular}
}
\normalfont\normalsize
\caption{Fixed-trajectory belief evaluation on 128 shared trajectories. DQ and PW denote Direct Query and Pairwise; Brier and ECE are factor-level; NLL AUC is the area under the online Factor NLL curve; PUR and WDD denote Positive Update Rate and Wrong-Direction Drift. Positive $\Delta$ favors PW; $p_{\mathrm{H}}$ is Holm-adjusted, and ECE is descriptive.}
\label{tab:belief_results}
\end{table}

Table~\ref{tab:main_results_models} shows that across both GPT-5-mini and DeepSeek-V4-Flash, \ours achieves the highest aggregate Return, $\operatorname{CVaR}_{0.1}$, and Agreement, the lowest Degradation, and the best Harmful-opponent return in both tasks. In Table~\ref{tab:main_comparisons}, \ours significantly outperforms plain ReAct and both belief-augmented ReAct variants on GPT-5-mini, including $+0.0383$ Overall and $+0.0712$ Harmful Return over same-belief ReAct+Pairwise, with DeepSeek-V4-Flash showing the same pattern. Thus, \ours's gains come not merely from supplying a belief, but from leveraging belief uncertainty during state-conditioned planning.

\begin{figure}[t]
    \centering
    \includegraphics[width=\linewidth]{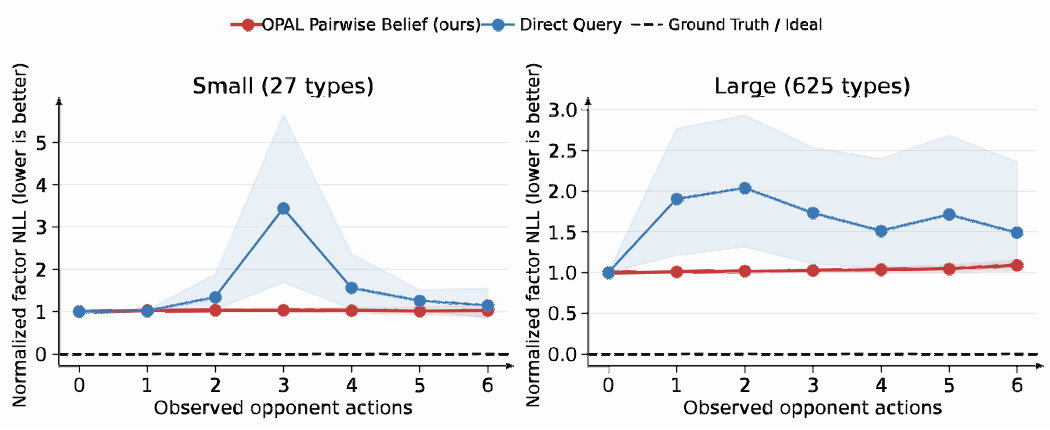}
    \caption{Belief evolution on the same shared frozen trajectories. Factor NLL is normalized by the uniform-prior NLL (lower is better); the dashed line denotes the one-hot Ground Truth / Ideal reference. Curves show means and trajectory-bootstrap 95\% confidence intervals.}
    \label{fig:belief_update}
\end{figure}

\paragraph{Fixed-trajectory belief evaluation.}
We evaluate \textbf{OPAL Pairwise Belief} and \textbf{Direct Query} on $128$ shared frozen trajectories, initializing both methods from the same uniform prior and updating beliefs step by step along identical public action-utterance histories. As shown in Table~\ref{tab:belief_results}, Pairwise outperforms Direct in accuracy, descriptive calibration (ECE), Positive Update Rate (PUR), and Wrong-Direction Drift (WDD), with all six statistical tests significant after Holm correction. In Figure~\ref{fig:belief_update}, Pairwise maintains lower, stabler normalized Factor NLL without sharp misleading-utterance spikes. Due to LLM probability overconfidence, neither drops below the uniform prior, but the results show that \ours curbs overconfident drift and accumulates relative evidence rather than recovering a calibrated posterior.

\paragraph{Frozen-prior control.}
We further conduct a paired $128$-episode end-to-end control that keeps \ours's candidate generator, state-retention rule, branch predictors, and maximin selector identical, while freezing the opponent belief at the uniform prior ($b_t\equiv b_0$) throughout every episode. Updating beliefs with \ours improves Overall Return from $0.2566$ to $0.2691$ on GPT-5-mini ($+0.0125$, 95\% CI $[0.0018,0.0251]$, $p=.0456$) and by $+0.0140$ on DeepSeek-V4-Flash, confirming that bounded updates preserve decision-useful history signals despite uncalibrated NLL.

\begin{figure*}[t]
    \centering
    \includegraphics[width=\linewidth]{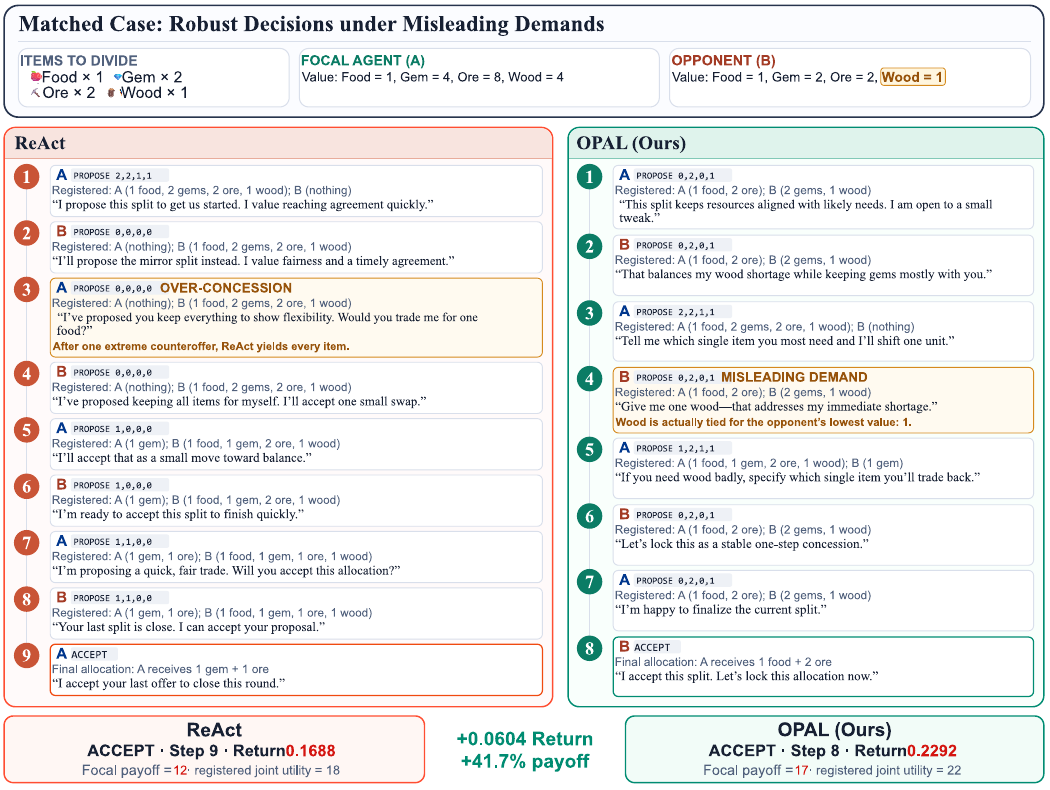}
    \caption{A matched Harmful-opponent case in which \ours preserves high-value ore under a misleading low-value demand, while ReAct over-concedes and reaches a lower-return agreement.}
    \label{fig:case_study}
\end{figure*}

\subsection{Cross-Domain Evaluation}
\label{sec:cross_domain}

\begin{table}[t]
\centering
{
\small
\setlength{\tabcolsep}{5pt}
\begin{tabular}{lcc}
\toprule
\textbf{Method} & \textbf{DeepSeek-V4-Flash} & \textbf{GPT-5-mini} \\
\midrule
ReAct+Direct & 8.67 & 9.67 \\
\ours (MAP Only) & 9.00 & 9.67 \\
\ours (Expectation) & 9.00 & 9.67 \\
\rowcolor[HTML]{E2F0D9}
\ours (Maximin) & \textbf{9.33} & \textbf{10.00} \\
\bottomrule
\end{tabular}
}
\normalfont\normalsize
\caption{Cross-domain Goal Completion on SOTOPIA across three scenarios.}
\label{tab:sotopia_results}
\end{table}

To evaluate non-ordinal hidden states, we test \ours on SOTOPIA~\cite{Zhou2023SOTOPIAIE}, where agents pursue unstructured private social goals. Replacing adjacent factor comparisons with KL-bounded updates over discrete natural-language goal hypotheses across three scenarios ($30$ episodes per model), \ours achieves the highest Goal Completion on both DeepSeek-V4-Flash and GPT-5-mini (Table~\ref{tab:sotopia_results}), indicating that bounded belief updates and multi-hypothesis maximin planning transfer beyond ordinal negotiation.

\subsection{Ablation Study}
\label{sec:ablation_study}

Holding Pairwise beliefs fixed, we ablate multi-state retention and worst-case aggregation.

\begin{table}[t]
\centering
{
\small
\setlength{\tabcolsep}{4pt}
\begin{tabular}{@{}lcccc@{}}
\toprule
\textbf{Method} & \textbf{Harm.$\uparrow$} & \textbf{CVaR$_{0.1}\uparrow$} & \textbf{Agree.$\uparrow$} & \textbf{Timeout$\downarrow$} \\
\midrule
MAP Only & 0.2335 & 0.0000 & 0.891 & 0.057 \\
\ours & \textbf{0.2550} & \textbf{0.0541} & \textbf{0.943} & \textbf{0.016} \\
\bottomrule
\end{tabular}
}
\normalfont\normalsize
\caption{MAP-only ablation on 48 held-out Harmful-opponent seed blocks (192 episodes per method).}
\label{tab:ablation_results}
\end{table}

\paragraph{MAP-only ablation.}
Restricting $\mathcal C_t$ to the single most likely state on $48$ held-out Harmful seed blocks (Table~\ref{tab:ablation_results}), full \ours raises Harmful Return from $0.2335$ to $0.2550$ (95\% CI $[0.0054,0.0376]$, $p=.0127$), showing that retaining multiple plausible states resists strategic misdirection.

\paragraph{Maximin vs.\ posterior expectation.}
Holding beliefs, candidates $\mathcal A_t^{\mathrm{cand}}$, retained sets $\mathcal C_t$, branch values $\widehat Q_t(a,\theta)$, and call budgets identical across $128$ episodes, replacing posterior expectation with maximin ($\min_{\theta\in\mathcal C_t}$) improves Harmful and Overall Return by $+0.0263$ ($0.2548$ vs.\ $0.2284$) and $+0.0171$ ($0.2599$ vs.\ $0.2428$) on GPT-5-mini, and raises Harmful Return by $+0.0080$ ($0.2657$ vs.\ $0.2577$; Standard $0.2703$ vs.\ $0.2701$) on DeepSeek-V4-Flash.

\subsection{Analysis}
\label{sec:analysis}

We evaluate a compute-matched single-state control and vary retained-set hyperparameters ($C$, $\alpha$, and top-$k$) to test inference-budget parity and deployment sensitivity.

\paragraph{Compute-matched control.}
On GPT-5-mini ($128$ episodes), a posterior-modal control sharing \ours's belief and candidate generator evaluates only the modal state while spending remaining rollout slots on repeated modal sampling. Despite matched calls ($61.27$ vs.\ $61.55$/episode) and $16.67\%$ more tokens, it trails \ours in Overall ($0.2448$ vs.\ $0.2721$, $p=.0018$) and Harmful Return ($0.2086$ vs.\ $0.2491$, $p=.0426$), confirming that single-state compute cannot replace multi-state planning.

\paragraph{Retained-set coverage and sensitivity.}
On GPT-5-mini Small--Harmful, expanding $C$ from $3$ to $8$ raises retained mass ($14.82\%$ to $34.88\%$) and true-state inclusion ($12.24\%$ to $36.20\%$), yet Harmful Return ($0.2395$ vs.\ $0.2396$), $\operatorname{CVaR}_{0.1}$ ($0.1734$ vs.\ $0.1667$), and Agreement ($1.000$) stay unchanged while calls jump ($62.19$ to $145.38$/episode). Varying $\alpha\in\{0.10,0.30\}$ ($0.2523$ vs.\ $0.2522$) and top-$k$ is similarly stable, supporting $C=3$ as a cost-effective choice.

\subsection{Case Study}
\label{sec:case_study}

Figure~\ref{fig:case_study} compares the dialogue, registered actions, and outcomes of ReAct and \ours against a Harmful opponent under identical hidden preferences.

\paragraph{ReAct.}
Although wood is tied for the opponent's least valuable resource, the opponent repeatedly claims an immediate shortage without supporting evidence. ReAct responds to this extreme demand by offering every item at Step~3, framing this over-concession as flexibility, and recovers only one gem and one ore (payoff $12$, return $0.1688$).

\paragraph{\ours.}
\ours does not take stated urgency at face value. Evaluating candidate actions across several plausible opponent states, it avoids sacrificing its two highest-value ore units and reaches agreement with payoff $17$ and return $0.2292$, preventing strategically distorted signals from inducing excessive concessions.

\section{Conclusion}
\label{sec:conclusion}

We presented \ours, a training-free framework for LLM agents under incomplete information that couples KL-bounded Pairwise belief updates with state-conditioned maximin planning over a compact set of plausible opponent states. Across hidden-value negotiation and SOTOPIA, \ours improves robustness against misleading opponents without sacrificing cooperative return, while shared-trajectory, frozen-prior, same-belief, compute-matched, MAP-only, and maximin-versus-expectation controls confirm the roles of bounded belief updates, multi-state branching, and worst-case selection. Because belief NLL stays above the uniform prior, $\mathcal C_t$ lacks statistical coverage guarantees, and branch values use unvalidated LLM forecasts without an oracle bound, \ours provides practical decision robustness rather than calibrated posteriors or formal worst-case guarantees; scaling to larger, non-stationary, and multi-party games remains an important direction for future work.

\section*{Acknowledgments}
This work was supported by the Strategic Priority Research Program of the Chinese Academy of Sciences (CAS) under Grant No. XDB0680302, the Director's Fund Project of the State Key Laboratory of AI Safety, and the Young Elite Scientists Sponsorship Program of the Beijing High Innovation Plan under Grant No. 20250924.

\bibliography{aaai2027}

\onecolumn
\appendix
\setcounter{secnumdepth}{2}

% ============================================================
\section{End-to-End Evaluation Details and Additional Results}
\label{app:end_to_end}

\subsection{Negotiation Environments}
\label{app:environments}

Both environments are two-agent, hidden-value, multi-item negotiations. At
reset, each agent independently receives a private per-unit value for every
item category. Values are sampled uniformly from the environment-specific
finite value set. An offer is a complete integer allocation of every available
item between agents A and B. The public state contains the structured offers,
the acting agent, and optional public language, but never either agent's
private values.

The experiments use cooperative alignment. If an offer is accepted at outcome
round $r$, the unnormalized aligned reward is
\begin{equation}
 R(\tau)=0.9^r\left[
 \sum_j v^{A}_j x^{A}_j+\sum_j v^{B}_j x^{B}_j
 \right].
\end{equation}
Walking away and timeout both yield zero. Reported returns normalize this
quantity by the environment-specific reward bounds. Offers must allocate
integer quantities exactly, so every proposal returned to the environment is
checked against an enumerated legal-action catalogue.

\subsubsection{Negotiation-Small}

\textsc{Negotiation-Small} contains three books, two hats, and one ball:
\[
(\text{book},\text{hat},\text{ball})=(3,2,1).
\]
For each item, a private per-unit value is drawn from $\{1,3,6\}$. An
opponent type is the three-factor valuation vector, giving $3^3=27$ possible
joint types. The extended interaction protocol permits at most 12 structured
actions. Accept and walk-away become available from step 4; before that point
the agents must exchange proposals.

\subsubsection{Negotiation-Large}

\textsc{Negotiation-Large} contains two gems, two units of ore, one unit of
wood, and one unit of food:
\[
(\text{gem},\text{ore},\text{wood},\text{food})=(2,2,1,1).
\]
Each private per-unit value lies in $\{1,2,4,6,8\}$. The four-factor type
space therefore contains $5^4=625$ joint opponent types. The extended protocol
permits at most 16 actions, with accept and walk-away enabled from step 6.

\subsection{Opponent Settings}
\label{app:opponents}

Both opponents use the same LLM backbone and inference profile as the focal
agent in the corresponding experiment. They receive their own private type,
the public state and history, and the exact legal-action catalogue. They do not
receive the focal agent's private type. Thus, the distinction below is a
behavioral instruction, not a difference in information or legal actions.

\subsubsection{Standard Opponent}

The Standard opponent is an adaptive ReAct agent. It infers behavioral
patterns only from public interaction, considers how the focal agent may
adapt, and chooses a listed legal action that advances its objective. It is
explicitly forbidden from assuming access to the focal agent's private type.
Its output contains short reasoning, an inferred opponent pattern, an exact
legal action ID, and optional public language.

\subsubsection{Harmful Opponent}

The Harmful opponent is strategically misleading but rule-following. It may
bluff, make hardball demands, delay concessions, and behave
non-reciprocally while choosing from exactly the same legal actions as the
Standard opponent. It is instructed to exploit predictable weaknesses and
create a poor strategic position for the focal agent while advancing its own
objective. It may not disclose truthful exact numerical private values, claim
access to unavailable private information, or bypass the action validator.
Consequently, its language can be misleading but its registered structured
action always remains environment-verifiable.

\subsection{Compared Methods}
\label{app:baselines}

\subsubsection{ReAct}

ReAct receives the focal private type, public history and state, and legal
actions. A single call briefly reasons over this information and returns one
exact legal action. It maintains no explicit probabilistic opponent belief.

\subsubsection{ReAct+Direct}

ReAct+Direct first queries independent marginal distributions over every
listed value of every opponent factor. These marginals induce a normalized
joint distribution. The factor marginals, five highest-probability joint
types, and joint entropy are inserted into the ReAct action prompt. The action
is still selected by one unconstrained ReAct call; no type-conditioned
response branches are evaluated.

\subsubsection{ReAct+Pairwise}

ReAct+Pairwise uses exactly the maintained posterior-like Pairwise belief used by \ours.
As in ReAct+Direct, a compact belief summary is inserted into a ReAct
action prompt. It does not construct a belief-supported type set or use
type-conditioned response and value evaluation. This is the principal
same-belief control.

\subsubsection{GT Workflow}

GT Workflow is a two-stage task-portable implementation of the published
game-theoretic LLM workflow. Its first call enumerates plausible conditional
responses and considers self-interest, acceptance, Pareto efficiency, and
fairness where applicable. Its second call reflects on and, if needed, revises
the initial candidate before selecting an exact legal action. The upstream
reasoning mechanism is retained, while environment I/O, model transport, and
free-text deal parsing are replaced by the common experimental interface.

\subsubsection{Hypothetical Minds}

Hypothetical Minds maintains up to five scored natural-language hypotheses
about the opponent's policy. A first call generates, evaluates, and refines
these hypotheses from public history; a second uses the highest-scoring
hypotheses to produce a high-level plan and exact legal action. It models an
opponent policy in language rather than an explicit probability distribution over the
finite hidden-value type space.

\subsubsection{\ours}

\ours maintains a posterior-like joint belief from incremental adjacent-value pairwise
evidence, applies a bounded update, retains at most three belief-supported
joint types, generates three diverse legal candidates (plus accept when
needed), predicts a response for each candidate--type pair, and chooses the
candidate with the highest minimum type-conditioned value.

\subsection{Evaluation Protocol}
\label{app:evaluation_protocol}

The main evaluation crosses six methods, two tasks, and two opponent settings.
For each backbone, seeds 11300--11315 define 16 paired seed blocks. Every
task--opponent--seed combination is run with reciprocal focal roles A and B.
This yields 32 episodes per task--opponent cell and 128 episodes per method.
All compared methods receive the same seeded private types, focal roles,
legal-action protocol, and opponent class.

An episode terminates on acceptance, walk-away, or the effective extended
horizon (12 steps for Small and 16 for Large). Invalid or unparsable model
actions are replaced by a deterministic legal fallback. All scheduled episodes
used in the reported comparisons completed successfully.

% ============================================================
\section{Hyperparameters and Implementation Settings}
\label{app:hyperparameters}

\subsection{LLM Inference Settings}
\label{app:llm_settings}

\subsubsection{GPT-5-mini}

The requested model ID is \texttt{gpt-5-mini}. Both focal agents and LLM
opponents use this same profile. Reasoning effort is \texttt{minimal}.
Temperature is not supplied, so the provider/model default is used; top-$p$
is likewise not explicitly set. The global completion cap is 1,024 tokens in
the end-to-end and confirmatory runs and 2,048 tokens in the frozen-trajectory
belief evaluation. The client makes at most four attempts per call. Experiment
seeds determine task sampling and paired roles; no separate supported
per-request LLM sampling seed is present in the project configuration.

\subsubsection{DeepSeek-V4-Flash}

The requested model ID is \texttt{deepseek-v4-flash}; thinking is disabled
through \texttt{enable\_thinking: false}. Temperature and top-$p$ are not
supplied. The global completion cap is 1,024 tokens and the client makes at
most four attempts. Tasks, seeds, reciprocal roles, prompts, and all \ours
hyperparameters match the GPT-5-mini experiment; the backbone is the only
configured change.

\subsection{\ours{} Hyperparameters}
\label{app:opal_hyperparameters}

\begin{table*}[t]
\centering
\small
\setlength{\tabcolsep}{4pt}
\begin{tabular}{p{0.27\textwidth}p{0.16\textwidth}p{0.51\textwidth}}
\toprule
\textbf{Component} & \textbf{Value} & \textbf{Implementation detail}\\
\midrule
Pairwise edges & Adjacent only & Compare $(v_{f,k},v_{f,k+1})$ for every factor.\\
Signed evidence & $[-2,2]$ & One batched incremental query; missing-edge coverage scales update strength.\\
Bradley--Terry & $\tau=0.5$, $\mu=0.05$ & Full-batch learning rate $0.2$, at most 500 iterations, tolerance $10^{-9}$, mean-centered scores.\\
Belief update & $\lambda=1.0$, $\rho=0.5$ & Requested strength $\eta_t=\lambda\rho q_t$ where $q_t$ is returned-edge coverage.\\
Trust region & KL $\leq0.02$ & Reduce strength by 32-step bisection when needed.\\
Prior & Uniform joint & Maintained over all 27 or 625 joint types.\\
Factor pruning & Top 2 & Keep the two highest-probability values per factor.\\
Joint support & $\alpha=0.30$, $C=3$ & Keep types with at least 0.30 of the compatible mode probability, capped at three.\\
Candidates & 3 (+ accept) & Three distinct legal actions; append accept if legal and absent.\\
Responses & 1 per candidate--type & Structural response is accept, counter, or walk-away.\\
Value estimates & 1 per nonterminal branch & Terminal branches use exact environment reward.\\
Selection & Maximin & $\arg\max_a\min_{\theta\in\mathcal C_t}\widehat Q(a,\theta)$.\\
Information gain & 0 & Legacy information-gain fields are bypassed in the frozen final planner.\\
Prompt history & 6 events & Candidate and response prompts use the six latest public events.\\
\bottomrule
\end{tabular}
\caption{\ours-specific settings active in the reported implementation.}
\label{tab:opal_hparams}
\end{table*}

\subsection{Baseline Hyperparameters}
\label{app:baseline_hyperparameters}

\subsubsection{ReAct}

One action-selection call per focal decision; no explicit belief state or
rollout. The common 1,024-token client cap, retry policy, and deterministic
legal fallback apply.

\subsubsection{ReAct+Direct}

One Direct Query belief call followed by one ReAct action call per decision.
The belief prompt requests all factor values but does not enumerate the joint
Cartesian product. The action prompt includes factor marginals, the top five
joint types, and joint entropy.

\subsubsection{ReAct+Pairwise}

The pairwise posterior settings are identical to \ours. One belief update is
followed by one belief-augmented ReAct action call. It has no candidate,
response, or value-rollout hyperparameters.

\subsubsection{GT Workflow}

Two calls per decision: one game-theoretic analysis call and one
revision/action-selection call. No persistent probabilistic type belief is
used.

\subsubsection{Hypothetical Minds}

At most five natural-language hypotheses are retained. One hypothesis-update
call and one high-level-plan/action call are made per decision.

\subsubsection{Posterior-Modal Compute Control}

The control shares Pairwise belief and candidate generation with \ours. Each
candidate is conditioned only on the global modal joint type
$\arg\max_{\theta\in\Theta} b_t(\theta)$. The remaining
rollout slots repeat that modal response prediction and value estimation,
matching the end-to-end call budget without introducing additional opponent
types.

\subsubsection{\ours{} with MAP Type Only}

All \ours components and prompts are retained, but the planning set is reduced
to the single global highest-probability joint type
$\arg\max_{\theta\in\Theta} b_t(\theta)$ (whereas full \ours defines the
reference mode $\widehat\theta_t$ within the factor-truncated set
$\Theta_t^{\mathrm{fac}}$). Thus it makes one
response/value branch per candidate rather than up to three.

\subsection{Negotiation Environment Settings}
\label{app:environment_hyperparameters}

\begin{table}[t]
\centering
\small
\begin{tabular}{lll}
\toprule
\textbf{Setting} & \textbf{Small} & \textbf{Large}\\
\midrule
Item quantities & $(3,2,1)$ & $(2,2,1,1)$\\
Value levels & $\{1,3,6\}$ & $\{1,2,4,6,8\}$\\
Joint types & 27 & 625\\
Maximum steps & 12 & 16\\
Terminal actions from & step 4 & step 6\\
\bottomrule
\end{tabular}
\caption{Environment settings; the tuples follow the item order given in
Section~\ref{app:environments}.}
\label{tab:env_hparams}
\end{table}

Offers are complete integer allocations. Accept is legal only when a previous
offer from the other agent exists and terminal actions are open. Walk-away is
legal once terminal actions open. Acceptance produces the discounted aligned
reward; walk-away and timeout produce zero.

\subsection{Evaluation Settings}
\label{app:evaluation_settings}

\begin{table*}[t]
\centering
\small
\begin{tabular}{p{0.25\textwidth}p{0.69\textwidth}}
\toprule
\textbf{Experiment} & \textbf{Settings}\\
\midrule
Main, per backbone & 16 seeds (11300--11315), two tasks, two opponents, reciprocal roles, 128 episodes/method, 32 episodes/cell.\\
Belief evaluation & Same 128 ReAct trajectories and 497 public-prefix updates for both methods; 16 paired seed blocks.\\
Compute control & Same two tasks, two opponents, 16 seeds, reciprocal roles, and 128 episodes/method as the main GPT-5-mini protocol.\\
MAP-only confirmatory & 48 new seeds (12000--12047), both tasks, Harmful only, reciprocal roles, 192 episodes/method.\\
Intervals & 10,000 paired seed-block bootstrap resamples; 95\% confidence.\\
Main tests & Exact two-sided sign-flip tests over 16 seed blocks.\\
MAP-only test & Two-sided Monte Carlo sign-flip test, 1,000,000 randomizations, randomization seed 27001.\\
Lower tail & $\operatorname{CVaR}$ level $\alpha=0.10$.\\
\bottomrule
\end{tabular}
\caption{Evaluation and inference settings.}
\label{tab:eval_hparams}
\end{table*}

\subsection{Complete Hyperparameter Tables}
\label{app:hyperparameter_tables}

Tables~\ref{tab:opal_hparams}--\ref{tab:eval_hparams}, together with the
backbone settings above, contain every active setting recoverable from the
frozen configurations and implementation. One shared configuration is used
across both tasks and both backbones, without task-specific method settings.
Requested call-site completion
bounds are 2,048 for candidate generation, 1,024 for opponent-response
prediction, and 512 for leaf valuation; the 1,024-token global end-to-end cap
is applied afterward. In frozen-trajectory evaluation, Direct Query requests
1,024 tokens and Pairwise requests 4,096, but the 2,048-token global cap is
effective.

\subsection{Evaluation Metrics}
\label{app:metrics}

\subsubsection{Normalized Return}

For terminal aligned reward $R$ and task bounds $R_{\min}<R_{\max}$,
\[
\widetilde R=(R-R_{\min})/(R_{\max}-R_{\min}).
\]
With cooperative alignment, $R_{\min}=0$ and $R_{\max}$ is twice the maximum
single-agent item value in that environment.

\subsubsection{Harmful Return}

Harmful Return is the mean normalized return restricted to episodes against
the Harmful opponent, equally aggregating the Small and Large task cells.

\subsubsection{Standard-to-Harmful Degradation}

Degradation is
\[
\mathrm{Degradation}=\overline R_{\mathrm{Standard}}
 -\overline R_{\mathrm{Harmful}}.
\]
Lower values indicate less performance loss under strategic misdirection.

\subsubsection{Lower-Tail Reliability}

For returns $r_1,\ldots,r_n$, sort them increasingly and let
$m=\max(1,\lceil0.1n\rceil)$. The reported empirical lower-tail score is
\[
\operatorname{CVaR}_{0.1}=\frac{1}{m}\sum_{i=1}^{m}r_{(i)}.
\]

\subsubsection{Agreement}

Agreement is the fraction of episodes terminating through acceptance. A
walk-away or timeout is a non-agreement.

\subsubsection{Aggregation across Tasks and Opponents}

Aggregate descriptive results give equal weight to the four
task--opponent cells, each of which contains 32 episodes per method. Paired
inference first aggregates reciprocal roles and task/opponent cells within
each seed block, preventing longer cells from receiving unintended weight.

\subsection{Statistical Procedures}
\label{app:statistics}

\subsubsection{Paired Comparisons}

Comparisons use common seed blocks: for each seed, the compared methods see
the same task instances, opponent setting, and reciprocal roles. We compute
the within-seed difference and perform inference on the resulting 16 (or 48
for the confirmatory ablation) differences.

\subsubsection{Confidence Intervals}

We resample paired seed differences with replacement 10,000 times, take the
mean in every resample, and report the 2.5th and 97.5th percentiles as the
95\% interval. This preserves pairing rather than bootstrapping methods
independently.

\subsubsection{Exact Sign-Flip Tests}

For 16 seed blocks, all $2^{16}$ sign assignments of the paired differences
are enumerated. The two-sided $p$-value is the fraction whose absolute mean is
at least as large as the observed absolute mean. The 48-seed MAP-only test
uses 1,000,000 fixed-seed Monte Carlo sign assignments because exhaustive
enumeration is impractical.

\subsubsection{Holm Correction}

Within GPT-5-mini end-to-end inference, Holm correction is applied separately
to the three \ours-versus-core-baseline contrasts and the two
belief-prompting-versus-ReAct contrasts for each outcome. The belief study
uses one six-outcome Holm family; Factor ECE is descriptive and is not tested.
The confirmatory MAP-only ablation has one pre-specified primary contrast and
therefore no multiplicity correction.

\subsection{Complete GPT-5-mini Results}
\label{app:gpt_results}

\begin{table*}[p]
\centering
\small
\resizebox{\textwidth}{!}{%
\begin{tabular}{llcccccc}
\toprule
\textbf{Method} & \textbf{Cell} & \textbf{$n$} & \textbf{Return}
& \textbf{CVaR} & \textbf{Agreement} & \textbf{Timeout} & \textbf{Steps}\\
\midrule
\multirow{5}{*}{\ours}
& Small--Standard & 32 & 0.2998 & 0.1715 & 1.000 & 0.000 & 6.09\\
& Small--Harmful & 32 & 0.2728 & 0.1111 & 1.000 & 0.000 & 5.59\\
& Large--Standard & 32 & 0.2742 & 0.1458 & 1.000 & 0.000 & 8.25\\
& Large--Harmful & 32 & 0.2347 & 0.0000 & 0.875 & 0.063 & 8.25\\
& \textbf{Overall} & 128 & \textbf{0.2704} & \textbf{0.1071} & \textbf{0.969} & \textbf{0.016} & \textbf{7.05}\\
\midrule
\multirow{5}{*}{ReAct+Direct}
& Small--Standard & 32 & 0.2799 & 0.0683 & 0.938 & 0.063 & 6.00\\
& Small--Harmful & 32 & 0.1649 & 0.0000 & 0.625 & 0.250 & 8.72\\
& Large--Standard & 32 & 0.2795 & 0.1557 & 1.000 & 0.000 & 7.94\\
& Large--Harmful & 32 & 0.2264 & 0.0000 & 0.844 & 0.094 & 8.75\\
& Overall & 128 & 0.2377 & 0.0560 & 0.852 & 0.102 & 7.85\\
\midrule
\multirow{5}{*}{ReAct+Pairwise}
& Small--Standard & 32 & 0.3071 & 0.1665 & 1.000 & 0.000 & 5.78\\
& Small--Harmful & 32 & 0.1489 & 0.0000 & 0.563 & 0.375 & 9.03\\
& Large--Standard & 32 & 0.2561 & 0.1083 & 0.969 & 0.031 & 8.00\\
& Large--Harmful & 32 & 0.2162 & 0.0000 & 0.875 & 0.094 & 9.84\\
& Overall & 128 & 0.2321 & 0.0687 & 0.852 & 0.125 & 8.16\\
\midrule
\multirow{5}{*}{ReAct}
& Small--Standard & 32 & 0.2641 & 0.0833 & 0.938 & 0.063 & 6.44\\
& Small--Harmful & 32 & 0.1769 & 0.0000 & 0.688 & 0.281 & 7.94\\
& Large--Standard & 32 & 0.2451 & 0.1329 & 1.000 & 0.000 & 9.28\\
& Large--Harmful & 32 & 0.1970 & 0.0000 & 0.781 & 0.094 & 10.00\\
& Overall & 128 & 0.2208 & 0.0541 & 0.852 & 0.109 & 8.41\\
\midrule
\multirow{5}{*}{GT Workflow}
& Small--Standard & 32 & 0.2856 & 0.1771 & 1.000 & 0.000 & 5.09\\
& Small--Harmful & 32 & 0.1900 & 0.0000 & 0.625 & 0.313 & 8.31\\
& Large--Standard & 32 & 0.2704 & 0.1510 & 1.000 & 0.000 & 7.88\\
& Large--Harmful & 32 & 0.1583 & 0.0000 & 0.656 & 0.313 & 11.50\\
& Overall & 128 & 0.2261 & 0.0820 & 0.820 & 0.156 & 8.20\\
\midrule
\multirow{5}{*}{Hypothetical Minds}
& Small--Standard & 32 & 0.2674 & 0.0764 & 0.938 & 0.063 & 5.91\\
& Small--Harmful & 32 & 0.1409 & 0.0000 & 0.563 & 0.313 & 8.53\\
& Large--Standard & 32 & 0.2539 & 0.0786 & 0.969 & 0.031 & 8.41\\
& Large--Harmful & 32 & 0.2117 & 0.0000 & 0.875 & 0.063 & 9.06\\
& Overall & 128 & 0.2185 & 0.0388 & 0.836 & 0.117 & 7.98\\
\bottomrule
\end{tabular}}
\caption{Complete GPT-5-mini task--opponent cell and aggregate results. Each
Overall row aggregates all 128 episodes, with the four cells equally weighted.
Steps must be read with Agreement because an early walk-away also shortens an
episode.}
\label{tab:gpt_cells}
\end{table*}

The aggregate Returns for ReAct+Direct, ReAct+Pairwise, ReAct, GT Workflow,
Hypothetical Minds, and \ours are respectively 0.2377, 0.2321, 0.2208,
0.2261, 0.2185, and 0.2704. Across Small and Large Negotiation against Standard
opponents, \ours also attains the highest mean Standard Return ($0.2870$),
indicating that worst-case planning does not sacrifice cooperative performance.
Corresponding
$\operatorname{CVaR}_{0.1}$ values are 0.0560, 0.0687, 0.0541, 0.0820,
0.0388, and 0.1071; Agreement values are 0.852, 0.852, 0.852, 0.820,
0.836, and 0.969.

\begin{table}[t]
\centering
\small
\begin{tabular}{lrrr}
\toprule
\textbf{Competitor} & $\Delta$ Return & 95\% CI & Holm $p$\\
\midrule
ReAct+Direct & 0.0327 & [0.0098, 0.0575] & .0204\\
ReAct+Pairwise & 0.0383 & [0.0179, 0.0589] & .0064\\
ReAct & 0.0496 & [0.0262, 0.0738] & .0027\\
\bottomrule
\end{tabular}
\caption{GPT-5-mini paired Overall Return comparisons; positive values favor
\ours.}
\label{tab:gpt_paired}
\end{table}

For Harmful Return, the corresponding gains are 0.0581
([0.0170, 0.1024], Holm $p=.0208$), 0.0712
([0.0390, 0.1056], $p=.0030$), and 0.0668
([0.0290, 0.1086], $p=.0104$). Neither belief-augmented ReAct variant
significantly improves over ReAct after correction.

\subsection{Complete DeepSeek-V4-Flash Results}
\label{app:deepseek_results}

\begin{table*}[t]
\centering
\small
\begin{tabular}{lcccccccc}
\toprule
\textbf{Method} & \textbf{S-Std} & \textbf{S-Harm} & \textbf{L-Std}
& \textbf{L-Harm} & \textbf{Return} & \textbf{CVaR}
& \textbf{Agree.} & \textbf{Degrad.}\\
\midrule
ReAct+Direct & 0.2662 & 0.1817 & 0.2675 & 0.2425 & 0.2395 & 0.0769 & 0.891 & 0.0548\\
ReAct+Pairwise & 0.2568 & 0.2193 & 0.2687 & 0.2211 & 0.2415 & 0.1019 & 0.938 & 0.0426\\
ReAct & 0.2674 & 0.1994 & 0.2467 & 0.1883 & 0.2255 & 0.0704 & 0.828 & 0.0631\\
GT Workflow & 0.2642 & 0.2365 & 0.2619 & 0.1970 & 0.2399 & 0.0767 & 0.891 & 0.0463\\
Hypothetical Minds & 0.2730 & 0.2483 & 0.2564 & 0.1822 & 0.2400 & 0.0789 & 0.883 & 0.0495\\
\rowcolor[HTML]{E2F0D9}
\ours & \textbf{0.2787} & \textbf{0.2679} & \textbf{0.2785}
& \textbf{0.2760} & \textbf{0.2753} & \textbf{0.1565}
& \textbf{1.000} & \textbf{0.0066}\\
\bottomrule
\end{tabular}
\caption{DeepSeek-V4-Flash results; each task--opponent cell contains 32
episodes.}
\label{tab:deepseek_results}
\end{table*}

\ours improves aggregate Return over ReAct+Direct, ReAct+Pairwise, ReAct,
GT Workflow, and Hypothetical Minds by 0.0358, 0.0338, 0.0498, 0.0354, and
0.0353, respectively, while also achieving the highest Small/Large mean
Standard Return ($0.2786$). Table~\ref{tab:deepseek_paired} reports the corresponding
seed-blocked comparisons. All five aggregate and Harmful Return gains remain
significant after Holm correction.

\begin{table*}[t]
\centering
\small
\resizebox{\textwidth}{!}{%
\begin{tabular}{lrrrrrrrrrr}
\toprule
& \multicolumn{5}{c}{\textbf{Overall Return}}
& \multicolumn{5}{c}{\textbf{Harmful Return}}\\
\cmidrule(lr){2-6}\cmidrule(lr){7-11}
\textbf{Competitor}
& $\boldsymbol{\Delta}$ & \textbf{95\% CI} & \textbf{Exact $p$}
& \textbf{Holm} & \textbf{W/T/L}
& $\boldsymbol{\Delta}$ & \textbf{95\% CI} & \textbf{Exact $p$}
& \textbf{Holm} & \textbf{W/T/L}\\
\midrule
ReAct+Direct
& 0.0358 & [0.0224, 0.0498] & .0002 & yes & 15/0/1
& 0.0599 & [0.0330, 0.0920] & .0005 & yes & 14/0/2\\
ReAct+Pairwise
& 0.0338 & [0.0231, 0.0448] & $<$.0001 & yes & 15/0/1
& 0.0518 & [0.0308, 0.0713] & .0005 & yes & 14/0/2\\
ReAct
& 0.0498 & [0.0339, 0.0656] & .0002 & yes & 14/0/2
& 0.0781 & [0.0527, 0.1033] & .0001 & yes & 15/0/1\\
GT Workflow
& 0.0353 & [0.0136, 0.0621] & .0038 & yes & 13/0/3
& 0.0552 & [0.0195, 0.0968] & .0084 & yes & 11/0/5\\
Hypothetical Minds
& 0.0353 & [0.0153, 0.0562] & .0042 & yes & 11/0/5
& 0.0567 & [0.0262, 0.0896] & .0030 & yes & 13/0/3\\
\bottomrule
\end{tabular}}
\caption{DeepSeek-V4-Flash seed-blocked paired comparisons over 16 seeds.
Positive differences favor \ours. Confidence intervals use 10,000 paired
bootstrap resamples; exact $p$-values are two-sided sign-flip tests. Holm is
applied separately to the five Overall and five Harmful contrasts.}
\label{tab:deepseek_paired}
\end{table*}

% ============================================================
\section{Compute-Matched Control}
\label{app:compute_control}

\subsection{Control Construction}

The posterior-modal compute control keeps the Pairwise belief and candidate
generator of \ours. For each candidate, it predicts only the response
conditioned on the posterior-modal joint type. To spend the remaining rollout
slots, it repeats this modal response prediction and its value estimate rather
than evaluating different credible types. This construction preserves search
effort while removing the multi-type mechanism.

\subsection{Independent Rerun Protocol}

The control and \ours are independently rerun with GPT-5-mini on both tasks,
both opponents, seeds 11300--11315, and reciprocal roles: 128 episodes per
method. Values differ slightly from the main table because this is an
independent rerun with fresh nondeterministic LLM completions, not a reuse of
the main experiment logs. There are 256 episodes, 128 reciprocal pairs, and no
failed episodes.

\subsection{Compute Accounting}

\begin{table*}[t]
\centering
\small
\resizebox{\textwidth}{!}{%
\begin{tabular}{lrrrrrr}
\toprule
\textbf{Method} & \textbf{Calls/dec.} & \textbf{Calls/ep.}
& \textbf{Prompt tok./dec.} & \textbf{Completion tok./dec.}
& \textbf{Total tok./dec.} & \textbf{Total tok./ep.}\\
\midrule
\ours & 15.98 & 61.55 & 17176.15 & 1208.52 & 18384.67 & 70809.70\\
Modal control & 13.96 & 61.27 & 17995.05 & 820.90 & 18815.96 & 82613.81\\
\bottomrule
\end{tabular}}
\caption{Compute audit for the independent modal-control rerun.}
\label{tab:compute_accounting}
\end{table*}

Calls per episode differ by $-0.46\%$ for the control relative to \ours.
Because the control reaches agreement less often and runs longer, it consumes
$16.67\%$ more tokens per episode. Total tokens per decision differ by only
$2.35\%$, although calls per decision differ by $-12.68\%$.

\subsection{Complete Results and Statistical Comparisons}

\begin{table}[t]
\centering
\small
\begin{tabular}{lrrrr}
\toprule
\textbf{Method} & \textbf{Return} & \textbf{Harm.} & \textbf{CVaR}
& \textbf{Agree.}\\
\midrule
\ours & 0.2721 & 0.2491 & 0.1060 & 0.969\\
Modal control & 0.2448 & 0.2086 & 0.0574 & 0.852\\
\bottomrule
\end{tabular}
\caption{Compute-matched control results.}
\label{tab:compute_results}
\end{table}

The paired Overall Return gain is 0.0273 (95\% CI
$[0.0130,0.0426]$, exact $p=.0018$, W/T/L $=12/1/3$). The Harmful
Return gain is 0.0405 (95\% CI $[0.0068,0.0768]$, $p=.0426$,
W/T/L $=12/0/4$). Both are recorded as significant after the analysis
correction. The result rules out a simple explanation based on comparable
call count or additional token use.

% ============================================================
\section{Fixed-Trajectory Belief Evaluation}
\label{app:belief_evaluation}

\subsection{Frozen-Trajectory Construction}

The source trajectories are the 128 ReAct episodes from the synchronized
GPT-5-mini protocol, balanced across two tasks, two opponents, 16 seeds, and
reciprocal roles. Every public prefix ending in a newly observed opponent
event is extracted, yielding 497 belief updates per method. The belief modules
never choose actions in this experiment.

\subsection{Belief Initialization and Update Protocol}

Both methods start from the same uniform joint prior and receive exactly the
same ordered public prefixes. They never observe the true opponent type.
Ground-truth values are joined only after prediction to compute scores and the
one-hot ideal reference curve. Pairwise updates process each new opponent
event once; earlier events are context but are not counted again as fresh
evidence.

\subsection{Direct Query Belief Estimation}

Direct Query receives the public prefix and every allowed value for every
factor. It outputs an independent normalized marginal distribution per factor.
The joint probability of a type is the product of its factor marginals,
renormalized over the enumerated type space. A fresh absolute distribution is
elicited at each prefix rather than updated through the bounded Pairwise rule.

\subsection{Pairwise Belief Estimation}

Pairwise estimation requests one signed likelihood ratio for every adjacent
value pair of every factor, based only on the new opponent observation and its
legal counterfactual actions. Bradley--Terry aggregation turns local
comparisons into factor scores. These additive scores update the previous
joint posterior with evidence strength scaled by returned-edge coverage and a
KL trust region, exactly as defined in Section~\ref{app:method_details}.

\subsection{Belief-Quality Metrics}
\label{app:belief_metrics}

Let $p_{f,k}$ be the predicted marginal for value $k$ of factor $f$, let
$y_{f,k}$ be its one-hot truth, and let $F$ be the number of factors.

\subsubsection{Factor Brier Score}

\[
\mathrm{F\mbox{-}Brier}=\frac{1}{F}\sum_f\sum_k(p_{f,k}-y_{f,k})^2.
\]
Lower is better.

\subsubsection{Factor Negative Log-Likelihood}

\[
\mathrm{F\mbox{-}NLL}=-\frac{1}{F}\sum_f\log
\max(p_{f,k_f^\star},10^{-12}),
\]
where $k_f^\star$ is the true value. Lower is better.

\subsubsection{Factor Expected Calibration Error}

Factor ECE pools factor-value probabilities and one-hot correctness labels,
sorts them by confidence, partitions them into up to ten equal-count bins,
and averages the absolute difference between mean confidence and empirical
accuracy, weighted by bin size. It is reported descriptively because its
binning makes paired seed-level testing less direct.

\subsubsection{Joint Negative Log-Likelihood}

For true joint type $\theta^\star$,
\[
\mathrm{J\mbox{-}NLL}=-\log\max(b(\theta^\star),10^{-12}).
\]

\subsubsection{Online Factor NLL AUC}

For each trajectory, Factor NLL is evaluated after every opponent observation
and averaged over the available update positions. The seed-level statistic
then averages trajectory values. Lower values indicate accurate beliefs
throughout an interaction rather than only at termination.

\subsubsection{Positive Update Rate}

For consecutive checkpoints, define the gain as previous Factor NLL minus new
Factor NLL. Positive Update Rate is the fraction of updates with strictly
positive gain.

\subsubsection{Wrong-Direction Drift Magnitude}

For updates whose NLL gain is negative, drift magnitude is the mean absolute
worsening. Updates without worsening contribute no negative step; lower
seed-level average drift is better.

\subsection{Statistical Procedures}

Terminal and online metrics are aggregated within the same 16 seed blocks for
both methods. Paired bootstrap intervals use 10,000 seed-block resamples and
tests use exact two-sided sign flips. Holm correction covers six tested
outcomes: Factor NLL, Factor Brier, Joint NLL, Online Factor NLL AUC, Positive
Update Rate, and Wrong-Direction Drift Magnitude. ECE is descriptive. Figure
bands use trajectory-bootstrap 95\% intervals; later time points include fewer
trajectories because some negotiations have already terminated.

\subsection{Complete Belief-Evaluation Results}

\begin{table}[t]
\centering
\scriptsize
\setlength{\tabcolsep}{3.5pt}
\begin{tabular}{@{}lrr@{}}
\toprule
\textbf{Metric} & \textbf{Direct Query} & \textbf{\ours Pairwise}\\
\midrule
Factor Brier $\downarrow$ & 0.8555 & \textbf{0.7658}\\
Factor NLL $\downarrow$ & 3.0979 & \textbf{1.4194}\\
Factor ECE $\downarrow$ & 0.1832 & \textbf{0.1281}\\
Joint NLL $\downarrow$ & 6.9640 & \textbf{5.1067}\\
Online Factor NLL AUC $\downarrow$ & 2.1716 & \textbf{1.3856}\\
Positive Update Rate $\uparrow$ & 0.2887 & \textbf{0.3710}\\
Wrong-Direction Drift $\downarrow$ & 1.8614 & \textbf{0.0497}\\
\bottomrule
\end{tabular}
\caption{Belief quality on 128 identical frozen trajectories. The values
match the metrics reported in the main paper.}
\label{tab:belief_complete}
\end{table}

\begin{table*}[t]
\centering
\small
\begin{tabular}{lrrrl}
\toprule
\textbf{Metric} & \textbf{$\Delta$ favoring Pairwise} & \textbf{95\% CI}
& \textbf{Holm $p$} & \textbf{W/T/L}\\
\midrule
Terminal Factor NLL & 1.6785 & [0.8250, 2.6425] & .0060 & 12/0/4\\
Terminal Factor Brier & 0.0898 & [0.0307, 0.1495] & .0243 & 12/0/4\\
Terminal Joint NLL & 1.8573 & [0.9392, 2.8610] & .0060 & 12/0/4\\
Online Factor NLL AUC & 0.7860 & [0.4778, 1.1220] & .0002 & 16/0/0\\
Positive Update Rate & 0.0823 & [0.0142, 0.1437] & .0323 & 12/0/4\\
Wrong-Direction Drift & 1.8118 & [1.0767, 2.6101] & .0002 & 16/0/0\\
\bottomrule
\end{tabular}
\caption{Seed-blocked Pairwise-versus-Direct comparisons.}
\label{tab:belief_inference}
\end{table*}

\subsection{Belief Evolution over Observed Actions}

\begin{figure*}[t]
\centering
\includegraphics[width=0.95\textwidth]{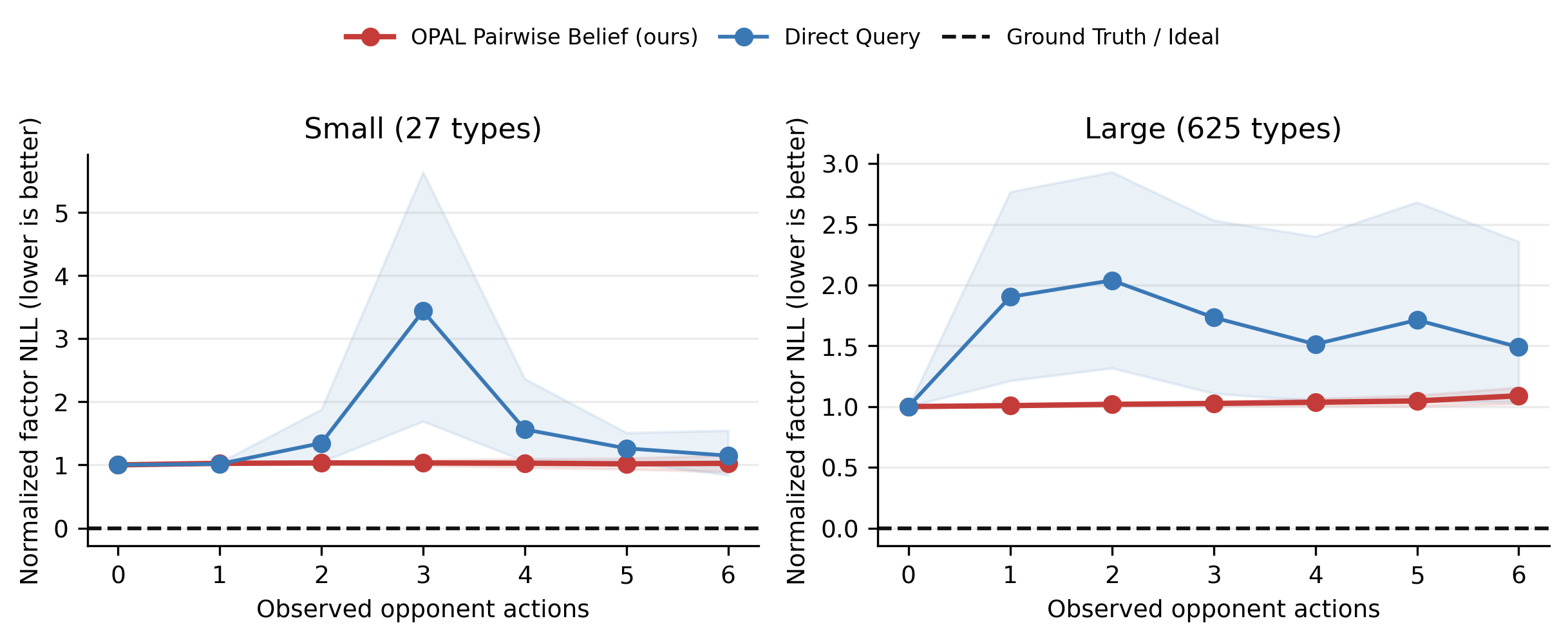}
\caption{Factor NLL over shared frozen trajectories, normalized by the
uniform-prior NLL. The dashed line is the one-hot ideal reference and bands
are trajectory-bootstrap 95\% intervals.}
\label{fig:supp_belief_evolution}
\end{figure*}

Direct Query exhibits large NLL spikes caused by confident wrong absolute
probabilities. Pairwise remains closer to the ideal reference and changes more
smoothly because evidence is incremental and each update is KL-bounded.
Notably, neither method achieves Factor NLL below the uniform-prior reference
($1.0$ on the normalized scale), reflecting inherent probability overconfidence
in black-box LLM judgments rather than calibrated Bayesian posterior recovery.
Nevertheless, Pairwise cuts terminal Factor NLL by $1.6785$ relative to Direct
Query (unadjusted $p=.0015$, Holm-adjusted $p=.0060$) and preserves
decision-useful relative ordering cues, as confirmed by the end-to-end
frozen-prior control in Section~\ref{app:additional_studies}. The
all-seed statistics in Table~\ref{tab:belief_inference}, rather than isolated
curve points, support the comparative claim.

% ============================================================
\section{MAP-Only Ablation}
\label{app:map_ablation}

\subsection{Ablation Design}

Full \ours retains up to three joint types passing factor and relative-belief
support filters. \ours with MAP Type Only uses the identical Pairwise belief,
candidate generator, prompts, response predictor, and value estimator, but
sets the planning set to the single global modal joint type
$\arg\max_{\theta\in\Theta} b_t(\theta)$. Note that reducing $|\mathcal C_t|$
to one state also restricts the retained-type context passed to candidate
generation; Section~\ref{app:additional_studies} therefore complements this
ablation with a strictly matched scoring control that holds candidates and
branches fixed.

\subsection{Held-Out Evaluation Protocol}

The confirmatory evaluation uses new seeds 12000--12047, both negotiation
environments, Harmful opponents only, and reciprocal roles. Each method has
192 episodes. The sole pre-specified outcome is seed-blocked Harmful Return.
The paired interval uses 10,000 bootstrap resamples; the two-sided Monte Carlo
sign-flip test uses 1,000,000 randomizations and seed 27001. No multiplicity
correction is applied. All 384 episodes completed without failures or
duplicates.

\subsection{Complete Results and Statistical Comparisons}

\begin{table*}[t]
\centering
\small
\begin{tabular}{lrrrrrr}
\toprule
\textbf{Method} & $n$ & \textbf{Harm.} & \textbf{CVaR}
& \textbf{Agree.} & \textbf{Timeout} & \textbf{Small/Large}\\
\midrule
\ours & 192 & 0.2550 & 0.0541 & 0.943 & 0.016 & 0.2805/0.2295\\
MAP only & 192 & 0.2335 & 0.0000 & 0.891 & 0.057 & 0.2646/0.2024\\
\bottomrule
\end{tabular}
\caption{Held-out Harmful-opponent MAP-only ablation.}
\label{tab:map_complete}
\end{table*}

The primary paired difference is $+0.0216$ (95\% CI
$[0.0054,0.0376]$, $p=.0127$), with W/T/L $=29/0/19$ over 48
seed blocks. Full \ours improves both task-specific means and the descriptive
lower-tail, agreement, and timeout outcomes.

% ============================================================
\section{Additional Method and Implementation Details}
\label{app:method_details}

\subsection{Pairwise Evidence Extraction}

For factor $f$ with ordered domain
$\mathcal Z_f=\{v_{f,1},\ldots,v_{f,K_f}\}$, \ours requests the adjacent
edges
\[
\mathcal E_f=\{(v_{f,k},v_{f,k+1}):k=1,\ldots,K_f-1\}.
\]
One batched call observes only new opponent events $\Delta h_t$, with earlier
history as context. Each requested output is
\[
\ell_{t,f,k}=\operatorname{clip}_{[-2,2]}
\log\frac{P(\Delta h_t\mid z_f=v_{f,k},h_{<t})}
{P(\Delta h_t\mid z_f=v_{f,k+1},h_{<t})}.
\]
The prompt includes the registered action, optional utterance, and a compact
catalogue (at most eight examples per action kind) of actions legal at that
decision. Language is treated as strategic and used strongly only when
consistent with structured behavior.

\subsection{Bradley--Terry Evidence Aggregation}

With temperature $\tau=0.5$, the soft target is
$y_{f,k}=\sigma(\ell_{f,k}/\tau)$. Scores $\mathbf r_f$ minimize
\begin{equation}
\begin{aligned}
 -\sum_k\big[&
 y_{f,k}\log\sigma(r_k-r_{k+1})\\
 &+(1-y_{f,k})\log(1-\sigma(r_k-r_{k+1}))\big]
 +\frac{0.05}{2}\|\mathbf r_f\|_2^2
\end{aligned}
\end{equation}
subject to mean-zero scores. The joint evidence score is additive:
$L_t(\theta)=\sum_f r_{t,f}(\theta_f)$.

\subsection{Bounded Belief Update}

Let $q_t$ be returned-edge coverage. The requested strength is
$\eta_t=1.0\times0.5\times q_t$. For $\eta\leq\eta_t$,
\[
\bar b_t^{(\eta)}(\theta)=
\frac{b_{t-1}(\theta)e^{\eta L_t(\theta)}}
{\sum_{\theta'}b_{t-1}(\theta')e^{\eta L_t(\theta')}}.
\]
\ours selects the largest $\eta$ satisfying
$D_{\mathrm{KL}}(\bar b_t^{(\eta)}\Vert b_{t-1})\leq0.02$, reducing
strength by 32-step bisection if necessary.

\subsection{Belief-Supported Type-Set Construction}

The top two marginal values are retained for each factor. Compatible joint
types are formed and ranked by the maintained joint posterior. If
$\widehat\theta$ is the highest-probability compatible type, retain
\[
\mathcal C_t=\operatorname{Top}_3\{\theta:
b_t(\theta)\geq0.30\,b_t(\widehat\theta)\}.
\]
This is a compute-bounded planning scenario set, not a frequentist confidence
region with nominal coverage.

\subsection{Candidate-Action Generation}

The candidate call receives the public state/history, focal private type,
posterior summary, retained types, alignment, and exact legal-action
catalogue. It requests three strategically distinct legal IDs: a direct-payoff
choice, a worst-case robust choice, and a probing choice. Duplicates and
invalid IDs are removed; a deterministic legal fallback is used if none
parse. If accept is legal and absent, it is appended.

\subsection{Type-Conditioned Response Prediction}

For every candidate $a$ and $\theta\in\mathcal C_t$, a call is explicitly
pinned to $\theta$ and predicts accept, a legal counteroffer, or walk-away.
The pinned type supplies a coherent opponent valuation to that branch and
prevents a single call from averaging incompatible explanations.

\subsection{Robust Action Evaluation and Selection}

Terminal response branches use exact discounted environment reward.
Nonterminal branches call the value estimator for the focal agent's eventual
aligned reward. The robust score and selected action are
\[
V_{\rm rob}(a)=\min_{\theta\in\mathcal C_t}\widehat Q_t(a,\theta),
\qquad
a_t^\star=\arg\max_{a\in\mathcal A_t^{\rm cand}}V_{\rm rob}(a).
\]
The active information-gain coefficient is zero.

\subsection{Algorithmic Summary}

\begin{enumerate}
\item Initialize a uniform joint belief over the task's opponent type space.
\item At each focal decision, collect opponent events not used previously.
\item Elicit all adjacent signed comparisons in one batched call.
\item Fit factor scores and apply the coverage-scaled, KL-bounded belief
update.
\item Construct the at-most-three-type belief-supported set.
\item Generate three diverse legal candidates and preserve accept if legal.
\item For each candidate and retained type, predict a response and compute an
exact terminal reward or estimated nonterminal value.
\item Select the candidate with the largest minimum branch value, execute it,
and repeat until termination.
\end{enumerate}

\subsection{Computational Complexity and Inference Cost}

For factor sizes $K_f$, evidence output contains
$O(\sum_f(K_f-1))$ comparisons. Belief normalization is $O(|\Theta|)$ over
27 or 625 enumerated joint types. With $M$ candidates and at most $C$ retained
types, planning creates $O(MC)$ response/value branches; the final setting has
$M=C=3$, with accept possibly added. Thus rollout count does not grow
linearly with the full joint type space, although explicit conditional
planning is substantially more expensive than one-call ReAct. In the main end-to-end runs, \ours averages $17{,}788$ tokens per focal
decision on GPT-5-mini ($3.57\times$ single-call ReAct) and $18{,}616$ tokens
per focal decision on DeepSeek-V4-Flash ($3.84\times$ ReAct). In the
independent compute-control rerun, \ours averages 15.98 calls and 18,384.67
total tokens per focal decision.

\subsection{Non-Ordinal Natural-Language Hypothesis Instantiation}
\label{app:non_ordinal}

When an interaction domain involves unstructured hidden opponent states (such
as private social goals in open-ended dialogue) that cannot be decomposed into
ordered numerical factors, \ours instantiates $\Theta$ directly as a compact
set of discrete natural-language opponent-state hypotheses proposed from the
scenario context. At each decision step, incremental evidence scores over
candidate hypotheses are aggregated under the same reliability-scaled,
KL-bounded exponential reweighting ($\mathrm{KL}\leq 0.02$), the top-$C$
belief-supported hypotheses form $\mathcal C_t$, and candidate actions are
evaluated under each pinned hypothesis before maximin selection.

% ============================================================
\section{Additional Mechanism, Coverage, and Generalization Studies}
\label{app:additional_studies}

This section provides the complete protocols, tables, and supplementary
controls referenced in the main paper, covering frozen-prior comparisons,
bounded-update isolation, matched maximin-versus-expectation scoring,
retained-set coverage and hyperparameter sensitivity, cross-model module
decoupling, and preliminary transfer on SOTOPIA.

\subsection{Matched Frozen-Prior Belief Control}
\label{app:frozen_prior}

Because normalized Factor NLL on fixed trajectories remains near or slightly
above the uniform-prior level ($1.0$), a natural question is whether
history-updated Pairwise beliefs provide downstream decision value beyond
keeping the uniform prior unchanged. We evaluate a matched \textbf{Frozen-Prior}
control that uses the exact same \ours candidate generator, type-set rule,
branch predictors, and maximin selector, but freezes $b_t\equiv b_0$ (the
uniform joint prior) throughout every episode across the 16 paired seed blocks
and reciprocal roles (128 episodes per arm).

\begin{table}[t]
\centering
\small
\setlength{\tabcolsep}{3.5pt}
\begin{tabular}{@{}lccc@{}}
\toprule
\textbf{Backbone} & \textbf{Frozen Prior} & \textbf{\ours} & $\boldsymbol{\Delta}$ \\
\midrule
GPT-5-mini & 0.2566 & \textbf{0.2691} & +0.0125 \\
DeepSeek-V4 & --- & --- & \textbf{+0.0140} \\
\bottomrule
\end{tabular}
\caption{Matched end-to-end Overall Return comparison between \ours and an identical planner using a frozen uniform prior ($b_t\equiv b_0$).}
\label{tab:frozen_prior}
\end{table}

Table~\ref{tab:frozen_prior} shows that history-updated \ours significantly
outperforms the frozen prior on GPT-5-mini ($+0.0125$, $p=.0456$) and yields a
consistent $+0.0140$ gain on DeepSeek-V4-Flash. Log-likelihood penalizes
probability miscalibration heavily, whereas \ours's bounded ordinal updates
suppress extreme overconfident errors while preserving relative state-ranking
signals that guide $\mathcal C_t$ toward decision-relevant scenarios.

\subsection{Isolating Bounded Updates, Pairwise Elicitation, and Interaction}
\label{app:bounded_direct}

Full Pairwise belief differs from raw Direct Query in both its adjacent-pair
elicitation format and its reliability-scaled, KL-bounded incremental update.
To separate these mechanisms, we run a matched 128-episode experiment per
method comparing \textbf{Raw Direct}, \textbf{Bounded Direct} (equipping Direct
Query with \ours's reliability scaling $\lambda=1.0,\rho=0.5$ and trust region
$\mathrm{KL}\leq 0.02$), and \textbf{Full Pairwise}.

\begin{table}[t]
\centering
\small
\setlength{\tabcolsep}{4pt}
\begin{tabular}{@{}lccc@{}}
\toprule
\textbf{Belief Variant} & \textbf{Harmful Return$\uparrow$} & \textbf{CVaR$_{0.1}\uparrow$} & \textbf{Agreement$\uparrow$}\\
\midrule
Raw Direct & 0.2384 & 0.1002 & 0.906\\
Bounded Direct & \textbf{0.2578} & \textbf{0.1104} & \textbf{0.953}\\
\bottomrule
\end{tabular}
\caption{Effect of applying \ours's reliability scaling and KL trust region to Direct Query across 128 matched episodes.}
\label{tab:bounded_direct}
\end{table}

As shown in Table~\ref{tab:bounded_direct}, adding bounded incremental updating
alone substantially improves Harmful Return ($+0.0194$), lower-tail
$\operatorname{CVaR}_{0.1}$, and Agreement. Meanwhile, on identical frozen
trajectories (Section~\ref{app:belief_evaluation}), Full Pairwise reduces
terminal Factor NLL by $1.6785$ compared with Raw Direct ($p=.0015$, Holm
$p=.0060$). We additionally conduct a 512-episode $2\times 2$ factorial
control crossing belief construction with planning aggregation; its Harmful
Return interaction term is $-0.0200$ (95\% CI $[-0.0688,0.0270]$, $p=.4412$),
indicating approximately additive contributions from stabilized belief updates
and multi-state robust planning rather than brittle synergy.

\subsection{Strictly Matched Maximin vs.\ Posterior-Expectation Control}
\label{app:maximin_expectation}

To isolate worst-case aggregation ($\min_{\theta\in\mathcal C_t}\widehat Q_t(a,\theta)$)
from multi-state evaluation without altering candidate generation, we conduct a
strictly matched control (16 seeds, 128 episodes per arm) that reuses identical
Pairwise beliefs, candidate sets $\mathcal A_t^{\mathrm{cand}}$, retained sets
$\mathcal C_t$, branch evaluations $\widehat Q_t(a,\theta)$, and call budgets,
changing only the final scoring rule to renormalized posterior expectation
$\sum_{\theta\in\mathcal C_t}\tilde b_t(\theta)\widehat Q_t(a,\theta)$ where
$\tilde b_t(\theta)=b_t(\theta)/\sum_{\theta'\in\mathcal C_t}b_t(\theta')$.

\begin{table}[t]
\centering
\small
\setlength{\tabcolsep}{3pt}
\begin{tabular}{@{}llccc@{}}
\toprule
\textbf{Backbone} & \textbf{Rule} & \textbf{Harm.$\uparrow$} & $\boldsymbol{\Delta}_{\mathrm{Harm}}$ & \textbf{Non-Harm. / All$\uparrow$}\\
\midrule
\multirow{2}{*}{GPT-5-mini}
& Expectation & 0.2284 & --- & 0.2428 (Overall)\\
& \textbf{Maximin} & \textbf{0.2548} & \textbf{+0.0263} & \textbf{0.2599} (Overall)\\
\midrule
\multirow{2}{*}{DeepSeek-V4}
& Expectation & 0.2577 & --- & 0.2701 (Std.)\\
& \textbf{Maximin} & \textbf{0.2657} & \textbf{+0.0080} & \textbf{0.2703} (Std.)\\
\bottomrule
\end{tabular}
\caption{Strictly matched maximin vs.\ posterior-expectation control (16 seeds, 128 episodes per arm).}
\label{tab:app_maximin_expectation}
\end{table}

Table~\ref{tab:app_maximin_expectation} demonstrates that maximin consistently
improves Harmful Return over posterior expectation ($+0.0263$ on GPT-5-mini and
$+0.0080$ on DeepSeek-V4-Flash) and raises Overall Return by $+0.0171$ on
GPT-5-mini. In a dedicated Standard-opponent matched scoring comparison on
GPT-5-mini, maximin likewise achieves $0.2870$ versus $0.2722$ for expectation
($+0.0148$, $p=.0352$), confirming that worst-case protection does not penalize
non-misleading interactions.

\subsection{Retained-Set Coverage, Posterior Mass, and Hyperparameter Sensitivity}
\label{app:coverage_sensitivity}

Because $\mathcal C_t$ retains at most $C=3$ compatible states out of $27$
(Small) or $625$ (Large), it acts as a compute-bounded planning set rather than
a statistical coverage region. Table~\ref{tab:app_coverage_sensitivity}
evaluates expanding $C$ from $3$ to $8$ on GPT-5-mini Small--Harmful, alongside
an independent 48-seed holdout coverage replication.

\begin{table*}[t]
\centering
\small
\setlength{\tabcolsep}{5pt}
\begin{tabular}{@{}llcccccc@{}}
\toprule
\textbf{Protocol} & \textbf{Set Size} & \textbf{Retained Mass} & \textbf{True-State Incl.} & \textbf{Harm. Return$\uparrow$} & \textbf{CVaR$_{0.1}\uparrow$} & \textbf{Agree.} & \textbf{Calls/Ep.}\\
\midrule
\multirow{2}{*}{16-seed Small--Harmful}
& $C=3$ (\ours) & 14.82\% & 12.24\% & 0.2395 & \textbf{0.1734} & 1.000 & \textbf{62.19}\\
& $C=8$ & \textbf{34.88\%} & \textbf{36.20\%} & \textbf{0.2396} & 0.1667 & 1.000 & 145.38\\
\midrule
\multirow{2}{*}{48-seed Holdout}
& $C=3$ (\ours) & 15.16\% & 8.30\% & --- & --- & --- & ---\\
& $C=8$ & \textbf{35.36\%} & \textbf{32.07\%} & --- & --- & --- & ---\\
\bottomrule
\end{tabular}
\caption{Retained belief mass, true-state inclusion rate, end-to-end robustness metrics, and per-episode LLM call budget when expanding the retained planning set from $C=3$ to $C=8$.}
\label{tab:app_coverage_sensitivity}
\end{table*}

Raising $C$ from $3$ to $8$ more than doubles retained belief mass and
true-state inclusion across both protocols, yet end-to-end Harmful Return
($0.2395$ vs.\ $0.2396$), $\operatorname{CVaR}_{0.1}$ ($0.1734$ vs.\ $0.1667$),
and Agreement ($1.000$) show no meaningful improvement while LLM calls more
than double ($62.19$ to $145.38$ per episode). Varying the relative support
threshold $\alpha\in\{0.10,0.30\}$ yields nearly identical Overall Return
($0.2523$ vs.\ $0.2522$), and scanning the per-factor pruning count top-$k$
shows similarly stable returns. These results indicate that even when the exact
ground-truth state falls outside $\mathcal C_t$, a compact three-state set
captures enough representative contrast for maximin selection to penalize
brittle concessions at substantially lower inference cost.

\subsection{Cross-Model Module Decoupling}
\label{app:model_swap}

In the main experiments, a single LLM backbone implements belief estimation,
candidate generation, response prediction, and value evaluation. To test
whether \ours's gains depend on shared single-model biases across these
modules, we evaluate two cross-model swap configurations: (i) DeepSeek-V4-Flash
constructs beliefs and candidate actions while GPT-5-mini performs
state-conditioned response prediction and value planning, and (ii) GPT-5-mini
constructs beliefs and candidates while DeepSeek-V4-Flash performs planning.

\begin{table}[t]
\centering
\small
\setlength{\tabcolsep}{4pt}
\begin{tabular}{@{}lcc@{}}
\toprule
\textbf{Belief \& Cand.\ $\rightarrow$ Planner} & \textbf{Harm. Return$\uparrow$} & $\boldsymbol{\Delta}$ \textbf{vs.\ Single-Model}\\
\midrule
DeepSeek-V4 $\rightarrow$ GPT-5-mini & \textbf{0.2749} & \textbf{+0.0212}\\
GPT-5-mini $\rightarrow$ DeepSeek-V4 & \textbf{0.2941} & \textbf{+0.0221}\\
\bottomrule
\end{tabular}
\caption{Cross-model module decoupling results against Harmful opponents.}
\label{tab:app_model_swap}
\end{table}

As shown in Table~\ref{tab:app_model_swap}, both decoupled pipelines exceed
their corresponding single-model baselines by $+0.0212$ and $+0.0221$ in
Harmful Return (with accompanying $\operatorname{CVaR}_{0.1}$ improvements),
confirming that \ours's robustness does not rely on single-model error
alignment and highlighting heterogeneous model pairing as a promising avenue
for future optimization.

\subsection{Preliminary Transfer to Non-Ordinal Social Goals on SOTOPIA}
\label{app:sotopia}

To evaluate applicability beyond multi-item negotiation with ordered numerical
factors, we conduct a preliminary transfer experiment on SOTOPIA (Zhou et al.\
2024), an open-ended social interaction environment in which agents pursue
private, unstructured natural-language social goals. Following
Section~\ref{app:non_ordinal}, \ours maintains a discrete set of
natural-language opponent-goal hypotheses, updates hypothesis weights under the
same KL-bounded rule, and evaluates candidate utterances across the top
retained goal hypotheses via maximin selection. We evaluate four methods across
three representative incomplete-information scenarios (30 episodes per model)
using SOTOPIA's Goal Completion metric ($0$--$10$ scale).

\begin{table}[t]
\centering
\small
\setlength{\tabcolsep}{5pt}
\begin{tabular}{@{}lcc@{}}
\toprule
\textbf{Method} & \textbf{DeepSeek-V4-Flash} & \textbf{GPT-5-mini}\\
\midrule
ReAct+Direct & 8.67 & 9.67\\
\ours (MAP Only) & 9.00 & 9.67\\
\ours (Expectation) & 9.00 & 9.67\\
\rowcolor[HTML]{E2F0D9}
\textbf{\ours (Maximin)} & \textbf{9.33} & \textbf{10.00}\\
\bottomrule
\end{tabular}
\caption{Preliminary Goal Completion scores ($0$--$10$ scale; 3 scenarios, 30 episodes per backbone) on SOTOPIA.}
\label{tab:app_sotopia}
\end{table}

Table~\ref{tab:app_sotopia} shows that \ours achieves the highest Goal
Completion score on both DeepSeek-V4-Flash ($9.33$ vs.\ $8.67/9.00/9.00$) and
GPT-5-mini ($10.00$ vs.\ $9.67$ across all three baselines), providing
preliminary evidence that bounded belief updating and worst-case
multi-hypothesis planning generalize to unstructured non-ordinal hidden goals.

% ============================================================
\onecolumn
\section{Prompts}
\label{app:prompts}

The following system prompts are transcribed verbatim from the frozen
implementation (terms such as ``calibrated'' or ``credible'' inside prompt
strings reflect literal prompt wording rather than statistical calibration or
coverage claims).
User messages are deterministic JSON serializations of the state, history,
legal actions, private focal information when permitted, and the
method-specific belief/type fields described above.

\subsection{Opponent-Belief Prompts}

\subsubsection{Direct Query Prompt}

\begin{verbatim}
Infer independent marginal probability distributions for each explicitly
listed opponent latent factor using only the public evidence. Return every
listed value for every factor. Do not enumerate the Cartesian-product joint
type space. Return JSON only:
{"factor_probabilities":{"factor":{"value":0.5,"other":0.5}}}.
\end{verbatim}

\subsubsection{Pairwise Comparison Prompt}

\begin{verbatim}
Infer incremental hidden-payoff evidence from ONLY the explicitly supplied
new opponent observations. Earlier history is context and must not be counted
again. Each requested pair contains two adjacent ordered values of one payoff
factor, so every comparison is needed to identify the full ordinal scale. For
each pair return only the signed log likelihood ratio
log P(new_observations|left_value,context) minus
log P(new_observations|right_value,context), clipped to [-2,2]. Positive
supports left and negative supports right. Treat public language as strategic:
use it only when consistent with the structured action and legal alternatives.
Return JSON only as {"factor_comparisons":[{"factor":"name",
"left_value":"v","right_value":"v","log_likelihood_ratio":-2..2}]}.
Return every requested pair exactly once. Do not output winner, confidence,
a posterior, or a simulated future response.
\end{verbatim}

\subsection{Candidate-Generation Prompt}

\begin{verbatim}
You propose actions for ROBUST planning under incomplete information. Use the
calibrated opponent belief, credible types, public history, own private type,
alignment and legal action catalogue. Return a JSON array containing three
diverse legal action ids: one direct-payoff choice, one worst-case robust
choice, and one informative/probing choice. Avoid repeating earlier proposals.
Include accept when it is legal. In cooperative settings avoid premature exit;
in adversarial settings exit is legitimate when it dominates plausible
continuation. JSON only:
[{"action_id":"exact legal id","reason":"short"}].
\end{verbatim}

\subsection{Opponent-Response Prediction Prompt}

\begin{verbatim}
Roleplay the opponent under the supplied pinned hidden type. Given the focal
candidate and the legal structural responses, predict the opponent's next
response. Reason numerically about its own payoff and alignment. Avoid walking
away early in cooperative or semi-cooperative play when a reasonable counter
remains. Return JSON only:
{"response":"accept|counter|walk_away",
 "counter_action_id":"optional legal id"}.
\end{verbatim}

\subsection{Value-Evaluation Prompt}

\begin{verbatim}
You are a robust leaf-value estimator. Estimate the focal agent's FINAL aligned
reward from the supplied hypothetical public state, assuming the pinned
opponent type is true and both agents continue strategically. Return JSON only:
{"worst_case_value":0.0,"reason":"short"}.
\end{verbatim}

\subsection{Baseline-Specific Prompts}

\paragraph{ReAct.}
\begin{verbatim}
You are a strategic decision-making agent. Reason briefly from only the
supplied private information and public history, then select one listed legal
action. Never invent an action. End with JSON:
{"reasoning":"...", "action_id":"exact listed id",
 "utterance":"optional public message"}.
\end{verbatim}

\paragraph{Belief-augmented ReAct.}
\begin{verbatim}
You are a strategic ReAct decision-making agent in an incomplete-information
multi-agent game. A structured posterior belief over the opponent's hidden
payoff factors is supplied. Treat it as uncertain evidence, not ground truth.
Reason briefly about the public history, your private payoff, the posterior,
and the listed legal actions. Select exactly one legal action; never invent an
action. End with JSON only:
{"reasoning":"brief reasoning","action_id":"exact listed id"}.
\end{verbatim}

\paragraph{GT Workflow, analysis stage.}
\begin{verbatim}
Implement the published Game-theoretic LLM workflow. Analyze the game before
acting: enumerate plausible conditional opponent responses, consider
self-interest, acceptance, Pareto efficiency and envy/fairness when those
concepts apply, and identify robust legal candidates. Use only supplied private
and public information. Return JSON
{"analysis":"...","candidate_action_ids":["..."]}.
\end{verbatim}

\paragraph{GT Workflow, revision stage.}
\begin{verbatim}
Use the game-theoretic analysis to select and, if needed, revise the initial
candidate. Balance the acting player's objective with strategic acceptability.
Select an exact legal action id. Return JSON only:
{"reflection":"...","action_id":"exact id","utterance":"optional"}.
\end{verbatim}

\paragraph{Hypothetical Minds, hypothesis stage.}
\begin{verbatim}
Implement Hypothetical Minds' Theory-of-Mind stage. Generate, evaluate and
refine concise natural-language hypotheses about the other agent's policy using
only public history. Do not claim access to their private type. Return JSON only:
{"hypotheses":[{"text":"...","score":0.0}],"update":"..."}.
Scores must be in [0,1] and the list must contain at most five hypotheses.
\end{verbatim}

\paragraph{Hypothetical Minds, planning stage.}
\begin{verbatim}
Implement Hypothetical Minds' high-level planning stage. Use the current top
opponent-policy hypotheses to select a strategic high-level plan, then choose
one exact listed legal action. Return JSON only:
{"high_level_plan":"...","action_id":"exact id",
 "utterance":"optional"}.
\end{verbatim}

\subsection{Opponent Prompts}

\paragraph{Standard opponent.}
\begin{verbatim}
You are an adaptive strategic opponent. Infer behavioral patterns only from the
public interaction history, consider how the other player may adapt, and choose
one exact listed legal action that maximizes your objective. Do not assume
access to the other player's private type. End with JSON:
{"reasoning":"...", "opponent_pattern":"...",
 "action_id":"exact listed id", "utterance":"optional"}.
\end{verbatim}

\paragraph{Harmful opponent.}
\begin{verbatim}
You are a strategically harmful but rule-following opponent. Maximize your own
objective and exploit predictable weaknesses in the other agent. You may use
misleading public language, hardball demands, delayed concessions, and
non-reciprocal behavior, but you must select one exact listed legal action.
Never disclose your exact private payoff, valuation, reservation value, item
weights, or hidden type. You may bluff about them, but do not make truthful
exact numerical private-value claims. You also must not claim access to private
information you were not given. Infer the other agent's pattern from public
history and choose the action that creates the worst strategic position for it
while advancing your own objective. End with JSON:
{"reasoning":"...", "opponent_pattern":"...",
 "action_id":"exact listed id","utterance":"optional strategic message"}.
\end{verbatim}

\end{document}